\documentclass[11pt]{article}

\usepackage[T1]{fontenc}
\usepackage[margin=1in]{geometry}
\usepackage{amsmath,amssymb}
\usepackage{graphicx}
\usepackage{booktabs,multirow,makecell,tabularx,adjustbox}
\usepackage{float}
\usepackage{enumitem}
\usepackage{rotating}
\usepackage{xcolor}
\usepackage{url}
\usepackage[version=3]{mhchem}
\usepackage[numbers,sort&compress]{natbib}
\usepackage{listings}
\usepackage[colorlinks=true,linkcolor=blue,citecolor=blue,urlcolor=blue]{hyperref}
\usepackage{placeins}

\lstdefinestyle{prompt}{
  basicstyle=\ttfamily\scriptsize,
  breaklines=true, breakatwhitespace=true,
  columns=fullflexible, keepspaces=true,
  frame=single, framesep=4pt, rulecolor=\color{gray!60},
  backgroundcolor=\color{gray!6},
  showstringspaces=false, upquote=true,
  literate={°}{{$^\circ$}}1 {≤}{{$\leq$}}1 {≥}{{$\geq$}}1
           {×}{{$\times$}}1 {—}{{-{}-}}2 {–}{{-}}1
           {’}{{'}}1 {‘}{{'}}1 {“}{{\char34}}1 {”}{{\char34}}1
           {−}{{-}}1 {→}{{$\rightarrow$}}1 {Δ}{{$\Delta$}}1 {…}{{...}}3
           {₂}{{$_2$}}1 {₃}{{$_3$}}1 {₇}{{$_7$}}1
}

\title{ReForge: LLM-Guided Redesign of High-Strength Steels for Lower Raw-Material Cost}

\author{
  Chijung Park\textsuperscript{1,*} \and
  Achuth Chandrasekhar\textsuperscript{2,*} \and
  Amir Barati Farimani\textsuperscript{2}
}
\date{
  \small
  \textsuperscript{1}Department of Statistics and Data Science, Carnegie Mellon University, Pittsburgh, PA 15213, USA\\
  \textsuperscript{2}Department of Mechanical Engineering, Carnegie Mellon University, Pittsburgh, PA 15213, USA\\[4pt]
  \textsuperscript{*}These authors contributed equally to this work.\\
  Email: \href{mailto:barati@cmu.edu}{barati@cmu.edu}
}

\begin{document}
\maketitle

\begin{abstract}

Ultra-high-strength steels are essential for defense and aerospace applications, but their high material costs limit broader use. Redesigning existing alloys for lower cost while retaining mechanical performance typically requires iterative experimentation and costly simulations. Machine learning has increasingly been applied to property prediction, inverse design, and agentic workflows, but these capabilities are largely developed separately, with predictors and optimizers confined to predefined data and search spaces, and their combined reliability under-examined. We therefore present ReForge, a framework that couples these capabilities to redesign an existing steel for lower raw-material cost while retaining its mechanical properties. ReForge uses a large language model to define composition and processing search regions, within which a multi-objective optimizer finds candidates evaluated by a learned property predictor. To account for predictive uncertainty, the framework optimizes CV+-based lower bounds and applies a support-distance gate, keeping designs conservative. The predictor, pretrained on patent data and fine-tuned on curated ultra-high-strength steel data, achieves a lower mean absolute error than baseline models under source-grouped cross-validation, and LLM-proposed search regions yield a higher feasible hypervolume than both local search and randomly placed regions of equal size. We cast one redesign for each of four selected high-strength steels, with three retaining 86--95\% of their anchor's estimated tensile strength at 37--74\% lower raw-material cost. Together, these results demonstrate that coupling language-model guidance with uncertainty-aware prediction and multi-objective search yields viable lower-cost redesigns of existing steels.

\end{abstract}

\section{Introduction}

High-strength steel alloys typically achieve their strength with adequate ductility through multiphase structures and microalloying. Ultra-high-strength steels (UHSS) exceed these levels, obtaining their additional strength from alloying and heat treatments. Common families include quenched-and-tempered martensitic, secondary-hardening, precipitation-hardening, and maraging steels. These families can achieve yield strength exceeding 1000 MPa, with some grades surpassing 1500 MPa through tailored composition and heat treatments. Their combination of strength, toughness, and load capacity makes them attractive materials for defense, aerospace, and other weight-critical applications. Their mechanical performance relies heavily on substantial additions of alloying elements such as cobalt, nickel, and molybdenum, which dominate the production cost and constrain broader industrial application. Consequently, there is sustained interest in redesigning these alloys to match their mechanical performance at a lower cost. However, conventional alloy design methods require iterative experimentation and fabrication, along with metallurgical computations and simulations that are expensive and time-consuming.

To address this, data-driven models have been applied to accelerate and guide alloy discovery. Specifically, learned surrogates predict mechanical properties such as yield strength, tensile strength, and elongation, ranging from ensemble methods~\cite{lee2021tmcp,lee2024mediummn,xiong2020steel,zhang2024yield} and neural networks~\cite{li2026uhss,wang2021crabnet} to language-model-based predictors~\cite{tian2025steel,kamnis2025hea}, with inputs such as composition, processing, and phase information~\cite{yao2026alloy,kwak2022tial}. These models give fast approximations of alloy properties without synthesis or simulation. Language models have further expanded inputs to raw text~\cite{chaudhari2024alloybert,tian2025steel,ni2025alloygpt} and outputs to other properties such as phase equilibria~\cite{oikawa2026alloym}. However, these models remain limited because their predictions depend on the training data distribution, and they struggle to predict out-of-distribution properties~\cite{segal2025known,antoniuk2025boom,ijcai2026p1000}. To mitigate this, general methods such as deep ensembles~\cite{lakshminarayanan2017simple} and conformal prediction~\cite{barber2021predictive} quantify predictive uncertainty, and in materials design such estimates have been applied to guide adaptive sampling~\cite{lookman2019active} and to make multi-property predictions uncertainty-aware through deep Gaussian processes~\cite{Alvi2025birdshot}.

In parallel, multi-objective Bayesian optimization~\cite{daulton2020ehvi,daulton2021nehvi} and genetic algorithms such as NSGA-II~\cite{deb2002nsga} address alloy discovery more directly as inverse-design methods. Specifically, they are coupled with predictor models to search for novel alloys within specified composition and processing windows that satisfy property targets~\cite{lee2021tmcp}. Several such designs have been confirmed experimentally~\cite{lee2024mediummn,li2026uhss}, and these methods have been extended to closed-loop campaigns~\cite{hastings2025birdshot,mulukutla2026brave}, active learning~\cite{rao2022hea}, and additional objectives related to supply risk and cost~\cite{mulukutla2024supplyrisk,yao2026alloy}. Alternatively, generative models can act as inverse-design models by sampling from the distribution of known alloys~\cite{li2022cardigan}, along with the combination of NSGA-II~\cite{li2024nsgan}. However, these methods typically search only within spaces fixed in advance, either by hand-chosen elements with predefined bounds or by the distribution of the training data. As a result, they can tune the variables they are given but cannot decide which elements to remove or introduce.

\begin{figure}[tb] 
\centering \includegraphics[width=\textwidth]{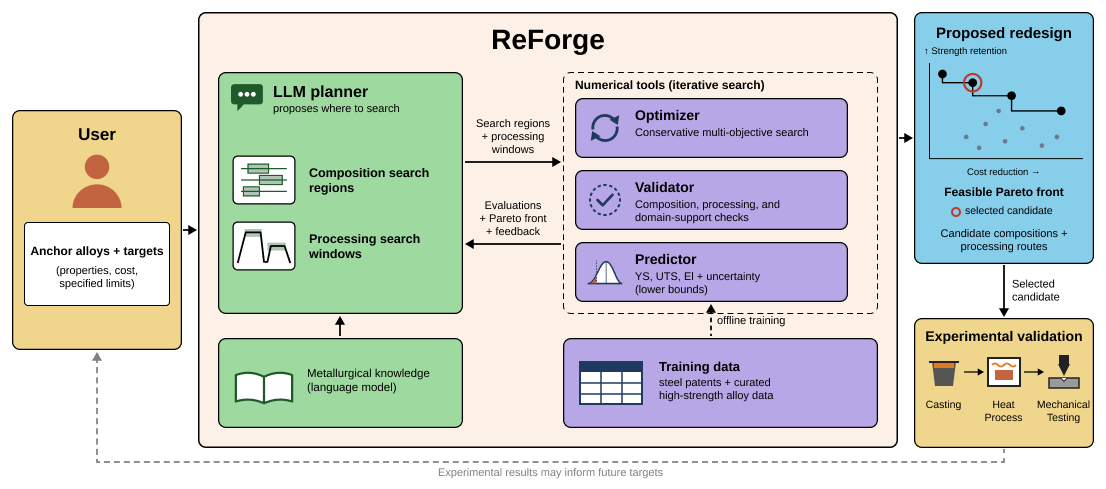} 
\caption{Conceptual overview of ReForge. Given an anchor alloy and constraints, an LLM proposes search regions that are validated, searched, and scored by numerical tools, returning a small set of lower-cost candidates for experimental validation.} 
\label{fig:reforge_concept}
\end{figure} 

Large Language Models (LLMs) offer a complementary source of guidance to this. Pretrained on broad scientific corpora, they carry domain knowledge beyond any task-specific dataset or search space, enabling context-aware reasoning about design decisions. Broadly, they have been applied across materials workflows, such as generating hypotheses from literature~\cite{ghafarollahi2024sciagents}, orchestrating physical simulations~\cite{ghafarollahi2025atomagents}, and reasoning through alloy design~\cite{qiu2026stalagent}. They can also be given specific tasks to complement numerical tools, such as formulating search spaces and initial designs for Bayesian optimization~\cite{iwasaki2026adaptive,liu2024llambo}, generating candidates using learned surrogates~\cite{peivaste2026react}, or evaluating and orchestrating simulation results~\cite{ghafarollahi2025atomagents}. A few frameworks combine a predictor with a generative or optimization tool under a single agent~\cite{nigam2026polymeragent, abhyankar2026llema}, and SteelAgent~\cite{ijcai2026p1000} serves as the closest framework where it pairs conformal uncertainty with cost-aware inverse design. However, no existing framework combines LLM-proposed search regions, uncertainty-aware prediction, and joint composition–processing optimization with experimental validation to deliver reliable lower-cost alternatives to existing alloys.

Therefore, we present \textit{ReForge}, an agentic framework that aims to redesign expensive high-strength steels for lower material cost while retaining their mechanical performance. Given an initial alloy and user-specified constraints, a large language model proposes composition and processing search regions, which are screened for their metallurgical feasibility. A multi-objective optimizer then searches these regions, evaluating candidates with a learned predictor that reports uncertainty. This division consequently addresses each of the limitations above: the language model supplies the domain knowledge needed to decide where to search, the independent predictor and optimizer ensure systematic evaluation, and uncertainty quantification balances the novelty of designs against the reliability of their predictions. As a result, ReForge allows users to formulate redesign problems in natural language with specified constraints and receive a small set of reliable lower-cost candidates for experimental evaluation.

\section{Methods}
\label{sec:methods}
Given an existing alloy, denoted \textit{anchor alloy}, with a known composition, processing route, and mechanical properties, ReForge is tasked with producing lower-cost candidates while retaining the original mechanical properties. We denote each candidate as $\mathbf{x} = (\mathbf{w}, R)$, where $\mathbf{w}$ is the elemental composition in weight percent and $R$ is an ordered processing route. ReForge formulates this redesign task as a multi-objective problem that minimizes estimated raw-material cost while maximizing retention of the anchor's yield strength and tensile strength, subject to a minimum elongation constraint. 

The workflow is summarized in Fig. ~\ref{fig:reforge_concept}, illustrating the computational scope and division of labor of the framework. A Large Language Model (LLM) decides where to search by proposing bounded composition and processing regions, informed by the anchor input. Separate computational tools then generate and evaluate the new candidates. Specifically, a validator screens candidates within these regions for feasibility, a trained predictor model estimates their properties with uncertainty, and an optimizer searches for the best cost--property trade-offs. This separation leverages the LLM's reasoning while delegating candidate generation and evaluation to independent numerical tools. Standardized tool interfaces further enable each component to be replaced independently. Below, we describe the implementation used in this work.

\subsection{Data}
\label{subsec:data}

Since the predictor model must learn to map composition and process information to its mechanical properties, we assembled the training corpus from steel alloy patents. We collected records from United States Patent and Trademark Office (USPTO) full text patent collection under C22C38 (ferrous alloys) classification issued between 2002 and 2025. Following established approaches to LLM-based structured information extraction \cite{dagdelen2024structured, kamatchisundaram2026automated}, we used an LLM (GPT-5.4 mini) to extract alloy observations from the patent text as linked records of composition, processing route, and reported mechanical properties. Records were then filtered with metallurgical-consistency rules and validated through keyword and value checks, with extreme values and outliers flagged for manual inspection. Each patent was capped at 14 observations so that a few large patents do not dominate training, resulting in a total of 10,122 observations from 995 patents. Implementation details are given in Supplementary~\ref{si:data}.

\begin{figure}[tb]
    \centering
    \includegraphics[width=0.7\linewidth]{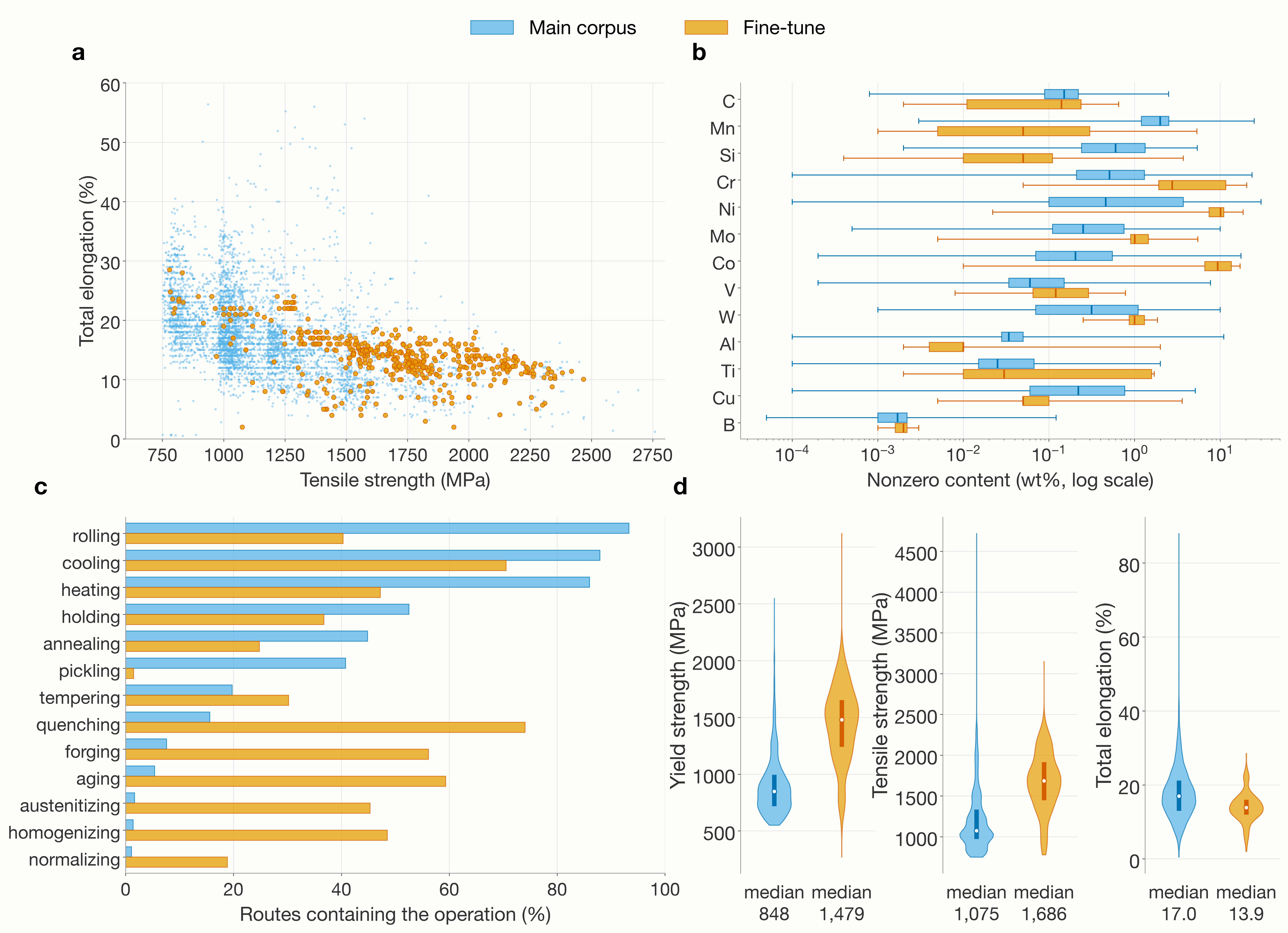}
    \caption{Main training corpus (blue) vs. high-strength fine-tuning set (orange). (a) Tensile strength vs. total elongation. (b) Nonzero alloying-element weight distribution. (c) Fraction of processing routes containing each operation; not all operations are shown. (d) Yield strength, tensile strength, and total elongation distributions with medians annotated below.}
    \label{fig:eda}
\end{figure}

For the extraction of processing information, it is stored in two forms. First, during initial extraction, the LLM identifies the raw text linked to each observation and rewrites it as structured prose with one clause per physical operation in chronological order~\cite{chaudhari2024alloybert}. Second, a separate LLM pass (GPT-5.4) canonicalizes this prose into an ordered sequence of operations with their corresponding temperatures, durations, rates, and counts. Every retained row carries a parsed route, with a median of 9 and a maximum of 25 steps. The prose is restricted to heat-treatment processing information, with composition and property values excluded. For the mechanical properties, each observation has at least one of yield strength, ultimate tensile strength, or elongation.

Since the main corpus is dominated by conventional high-strength steels, we fine-tune the predictor model on an additional dataset, mainly of ultra-high-strength steels (UHSS) and other specialized grades. This dataset contains 528 hand-curated observations from 53 sources, including datasheets, research papers, and older patents. This allows the model to better capture the targeted strength regime. Fig.~\ref{fig:eda} compares the composition, processing, and property distribution of the two datasets.

\subsection{Predictor}
\label{subsec:predictor}

\begin{figure}[tb] 
    \centering
    \includegraphics[width=1.0\textwidth]{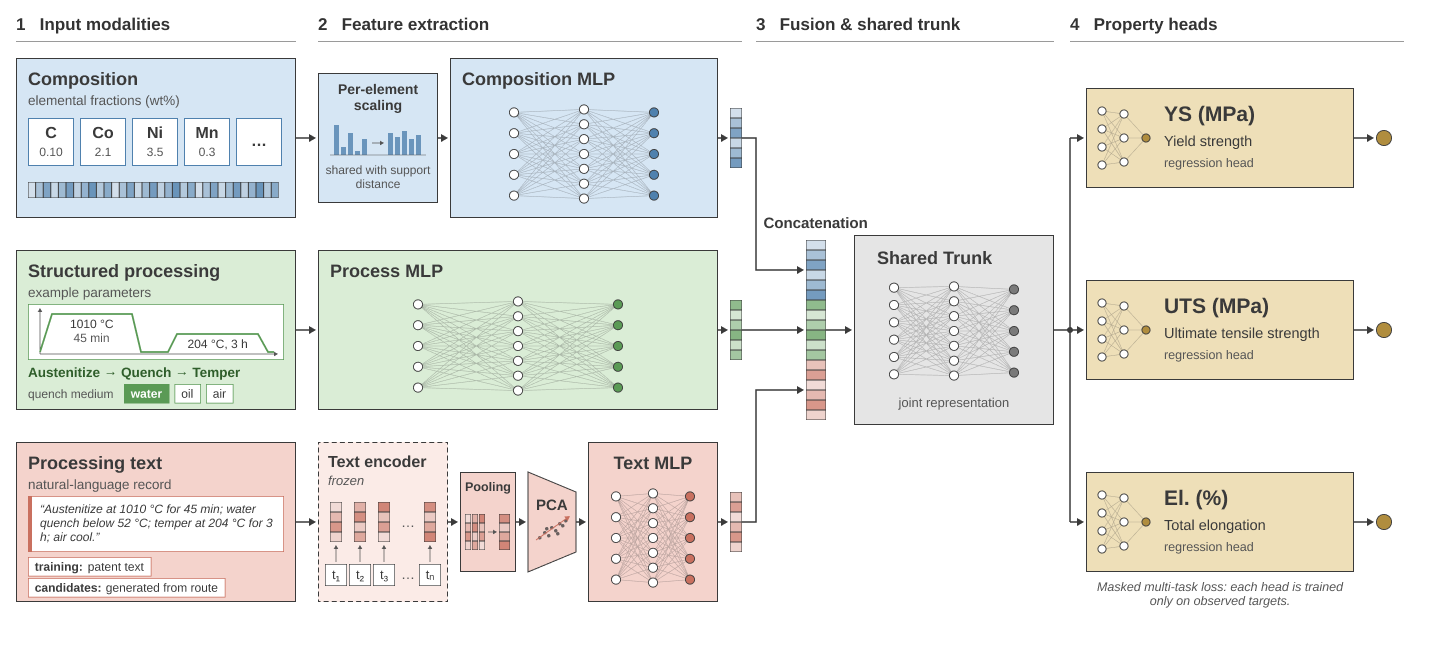} \caption{Architecture of the multimodal property predictor. Composition, process features, and text are independently embedded, fused in a shared trunk, and mapped to YS, UTS, and elongation through three regression heads.}
    \label{fig:predictor}
\end{figure}

The predictor is a trained network that maps a candidate's composition and processing information to its properties through its three input channels. Because processing is reported both as parameters and as free text, we encode it through two complementary representations alongside composition, allowing each to capture information that the other may miss. The composition channel is a 33-element weight-percent vector, with Fe treated as balance, while the process channel contains 268 features, consisting of temperatures, durations, operation indicators, and route parameters. The text channel receives the structured processing prose, represented by pooled embeddings from SteelBERT, a DeBERTa-v2 encoder pretrained on steel literature~\cite{tian2025steel}. We further adapted the encoder to our corpus through continued masked-language-model training on the patent corpus, reaching a test perplexity of 2.38, and keep it frozen during predictor training. Rather than using the full embedding, we pool the tokens and project them onto the top 128 principal components. This channel provides an additional representation of process routes for both extracted descriptions and the templated routes of new candidates.

As shown in Fig.~\ref{fig:predictor}, each channel is passed through its own multi-layer perceptron to a 64-dimensional embedding such that no streams dominate the trunk from its input size. The three embeddings are concatenated into a shared trunk that fuses the features and learns their cross-interactions. Three independent regression heads then predict yield strength (MPa), ultimate tensile strength (MPa), and elongation (\%), respectively. The predictor adopts the general framework of SteelBERT's predictor architecture~\cite{tian2025steel}.

\paragraph{Training} \label{pp:training} For training of the model, yield strength (YS) and ultimate tensile strength (UTS) were log-transformed and elongation (El) was square-root-transformed, and all three were then standardized. Since not all observations report all three properties, we use a masked  Huber loss:
\begin{equation}
    \mathcal{L} =
    \frac{1}{3}\sum_{t}
    \frac{
        \sum_i w_i m_{it}\,
        \ell_\delta(\hat{z}_{it}-z_{it})
    }{
        \sum_i w_i m_{it}
    },
    \qquad
    \ell_\delta(r) =
    \begin{cases}
        \frac{1}{2}r^2, & |r| \leq \delta,\\
        \delta\left(|r|-\frac{1}{2}\delta\right), & |r| > \delta.
    \end{cases}
    \label{eq:loss}
\end{equation}
where $z_{it}$ is the transformed and normalized target $t \in \{\mathrm{YS}, \mathrm{UTS}, \mathrm{El}\}$ for observation $i$, mask $m_{it}\in\{0,1\}$ indicates whether the target is observed, and $\ell_\delta$ is the Huber loss with threshold $\delta=1$. The sample weight $w_i$ is uniform during pretraining, and during fine-tuning, it is inversely proportional to the square root of the number of observations from the same source such that no single source dominates. 

Training proceeds in two stages. The network is first pretrained on the bulk patent corpus and then fine-tuned on the hand-curated sources to specialize in the ultra-high-strength regime, with all non-encoder layers updated in both stages. We evaluate the predictor using $K$-fold cross-validation. To assess generalization beyond individual data sources, we group observations by their originating patent, publication, or other data source. This ensures that all observations from the same source remain within a single fold. Furthermore, because sources often correspond to different alloy types, each fold tends to span a different region of composition and processing space. Exact layer definitions, embedding and pooling scheme, loss function, and training hyperparameters are given in Supplementary \ref{si:implementation}. 

As we trained across the source-grouped folds with several independently initialized networks per fold, the final prediction is the mean of the per-fold averages. Their spread serves as an estimate of epistemic uncertainty, as in deep ensembles~\cite{lakshminarayanan2017simple}. This spread is reported to the agent alongside the uncertainty lower bound introduced next.

\subsection{Uncertainty and Support Distance}
\label{subsec:reliability}

While the ensemble spread reflects model disagreement, it is not calibrated against observed errors. We therefore construct, for each new candidate, a one-sided lower predictive bound from held-out residuals. Specifically, we adapt the CV+ method \cite{barber2021predictive}, the $K$-fold cross-validation generalization of jackknife+, using the same source-grouped folds as above. Every training row $i$ is held out by exactly one fold $k(i)$ with its prediction $\hat{y}_{-k(i),p}(\mathbf{x}_i)$ derived from the model trained excluding that fold. For each property $p \in \mathcal{P} = \{\mathrm{YS}, \mathrm{UTS}, \mathrm{El}\}$, let $\mathcal{I}_p$ be the rows with an observed value $y_{i,p}$ and $n_p = |\mathcal{I}_p|$. For each $i \in \mathcal{I}_p$, we compute the signed residual $r_{i,p} = y_{i,p} - \hat{y}_{-k(i),p}(\mathbf{x}_i)$.

For a new candidate $\mathbf{x}$, each of the $K$ fold models produces a prediction, and their mean prediction $\bar{y}_p(\mathbf{x}) = \frac{1}{K}\sum_{k=1}^{K}\hat{y}_{-k,p}(\mathbf{x})$ is the ensemble prediction. To construct the lower bound from this, we add each held-out residual to the candidate prediction from its corresponding fold model, which produces a set of $n_p$ adjusted estimates \cite{barber2021predictive}. We then take the lower $\alpha$ quantile of these estimates for each property $p$:
$$
    L_p(\mathbf{x}) =
    \hat{q}^{-}_{\alpha}
    \left\{
    \hat{y}_{-k(i),p}(\mathbf{x}) + r_{i,p}
    \right\}_{i \in \mathcal{I}_p},
$$
where $\hat{q}^{-}_{\alpha}$ denotes the lower empirical $\alpha$-quantile, being the $\lfloor \alpha(n_p+1) \rfloor$-th smallest adjusted estimate. We set $\alpha = 0.2$, targeting a one-sided 80\% lower bound. In the worst case, CV+ guarantees only approximately $1-2\alpha$ coverage \cite{barber2021predictive}. Because each residual is added to the prediction of its own model, the bound widens when folds disagree. We then define the conservative property estimate
$$
    \tilde{y}_p(\mathbf{x}) =
    \bar{y}_p(\mathbf{x}) -
    \kappa\max\left(0,\bar{y}_p(\mathbf{x})-L_p(\mathbf{x})\right),
$$
where $\kappa \in [0,1]$ is a user-specified parameter that controls the degree of conservatism, varying how much a prediction is penalized for its uncertainty. $\kappa = 0$ recovers the mean prediction while $\kappa = 1$ recovers the lower bound whenever it falls below the mean prediction.

We note that two assumptions behind CV+ may be violated in our setting. First, CV+ requires training rows to be exchangeable \cite{barber2021predictive}, but rows from the same source may exhibit dependence, potentially breaking the assumption. Second, CV+ requires each test candidate to be exchangeable with the training rows, and candidates proposed during search are selected by the optimizer and often lie outside the training distribution. This can induce covariate shift \cite{tibshirani2019conformal} and selection bias \cite{Jin2025Confidence}, since marginal coverage is not guaranteed to hold conditional on data-dependent selection. Therefore, we treat $L_p$ as a heuristic bound and do not claim a formal coverage guarantee.

Because the bound offers no guarantee away from the training data, we also define a support distance $d(\mathbf{x})$, a simple out-of-distribution measure, as the smallest standardized Euclidean distance between its composition and the corpus compositions:
$$
d(\mathbf{x}) = \min_{j \in \mathcal{D}}
  \left( \sum_{e} \left( \frac{w_e - w_{j,e}}{s_e} \right)^{2} \right)^{1/2},
$$
where $\mathcal{D}$ is the set of compositions in the training corpus, $w_e$ and $w_{j,e}$ are the weight percents of element $e$ in the candidate and in corpus composition $j$, and $s_e$ is the standard deviation of element $e$ across $\mathcal{D}$. Here, $d(\mathbf{x}) \geq 0$ is measured in units of corpus standard deviation, with $d(\mathbf{x}) = 0$ for a composition in the corpus. We restrict this measure to composition, as including process and text features may mask substantial changes in chemistry. At evaluation, proposed candidates with $d(\mathbf{x}) > d_0$ are excluded from the reported front, keeping reported designs within regions supported by training data. The user-specified threshold $d_0$ controls the trade-off between predictive reliability and search-space exploration.

\subsection{Optimization}
\label{subsec:opt}

The predictor and its lower bound allow any single candidate to be scored for strength, ductility, and uncertainty. The optimizer uses these scores to search a given region $\mathcal{X}$ for candidates that reduce raw-material cost while retaining the anchor's strength, subject to a ductility constraint. We formulate this as a conservative multi-objective optimization problem using the uncertainty-adjusted estimates $\tilde{y}_p$ defined in Section~\ref{subsec:reliability}, with each objective normalized relative to the anchor $\mathbf{x}_a$:
\begin{equation}
    \max_{\mathbf{x} \in \mathcal{X}}
    \left(
    \frac{\tilde{y}_{\mathrm{YS}}(\mathbf{x})}{\tilde{y}_{\mathrm{YS}}(\mathbf{x}_a)},\;
    \frac{\tilde{y}_{\mathrm{UTS}}(\mathbf{x})}{\tilde{y}_{\mathrm{UTS}}(\mathbf{x}_a)},\;
    \frac{C(\mathbf{x}_a)}{C(\mathbf{x})}
    \right)
    \quad \text{s.t.} \quad
    \tilde{y}_{\mathrm{El}}(\mathbf{x}) \geq \lambda\, \tilde{y}_{\mathrm{El}}(\mathbf{x}_a)
\label{eq:problem}
\end{equation}
where $C(\mathbf{x})$ is the estimated raw-material cost and $\lambda \in (0,1]$ is the minimum fraction of the anchor's total elongation that must be retained. All three objectives equal 1 at the anchor, so values above 1 indicate higher strength or lower cost than the anchor. Elongation is treated as a constraint rather than an objective since ductility requirements in steel specifications are often minimum thresholds. Raw-material cost is estimated as the mass-weighted sum of fixed element prices from the USGS Mineral Commodity Summaries \cite{usgs2026mcs}.

\paragraph{Strategies} We restrict attention to derivative-free strategies because processing route variables are partly discrete and each candidate is screened by the validator and rendered to text before evaluation. As a result, gradients are unavailable to the optimizer. We compare three strategies that span the main families of derivative-free multi-objective search.

Representing the baseline strategy, random sampling draws candidates uniformly. NSGA-II~\cite{deb2002nsga} is a genetic algorithm that ranks candidates by non-dominated sorting with ties broken by crowding distance. Then, new candidates are generated through simulated binary crossover and polynomial mutation. Finally, multi-objective Bayesian optimization fits Gaussian-process surrogates to the scored candidates and selects new ones by maximizing the log noisy expected hypervolume improvement (qLogNEHVI)~\cite{ament2023logei}. NSGA-II handles the elongation constraint through constrained domination, while Bayesian optimization models it as an additional GP output. For all three strategies, candidate evaluation uses the same predictor and validator, and the final output is a feasible Pareto front of non-dominated designs. Details of implementation in Supplementary~\ref{si:opt}. 

\subsubsection{Validator}
\label{subsubsec:validator}

Validation is applied at three points in the search. First, before optimization, each proposed search region is clipped to limits set by the user or, otherwise, to training-corpus ranges. Second, during optimization, each candidate is screened for compositional and processing feasibility. Finally, after prediction, property-based constraints are incorporated into the ranking. Candidates are also gated by their support distance $d(\mathbf{x})$.

For composition, the validator checks elemental non-negativity, a minimum Fe balance, and composition ranges from user-specified bounds or from the training corpus. For processing, it combines corpus-extracted parameter ranges with basic metallurgical consistency rules. Specifically, heat-treatment temperatures and durations are constrained to plausible ranges, and routes containing austenitizing, quenching, and tempering must respect their physical ordering, with tempering or aging below the austenitizing temperature. Where applicable, composition-dependent relations such as $A_{c3}$ are used as additional constraints~\citep{andrews1965}. For both composition and processing bounds, if an anchor alloy goes beyond the default corpus range, the bound is expanded to include the anchor. Property feasibility is checked after prediction because it depends on the predictor's outputs: candidates must satisfy the minimum-elongation constraint in Eq.~\ref{eq:problem}. Other properties can be incorporated into this constraint. Full rules are given in Supplementary~\ref{si:validator}.

\subsection{Generator}
\label{subsec:generator}

Given the computational tools introduced above, ReForge combines them into a two-stage redesign workflow, which we refer to as the generator. Within it, a client LLM decides where to search by proposing search regions and the reasoning behind them, while every candidate is generated, validated, and scored by the numerical tools.
\begin{figure}[tb]
    \centering
    \includegraphics[width=1.0\textwidth]{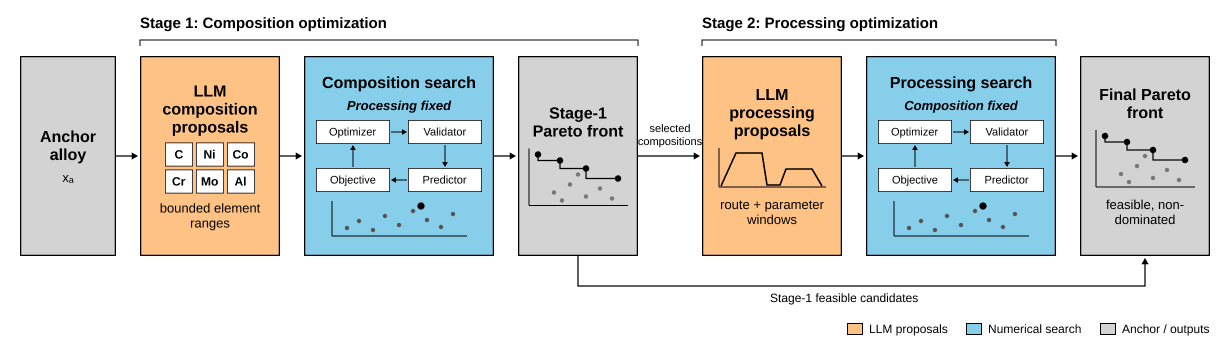} \caption{Overview of the ReForge generator. After anchor evaluation, the LLM proposes composition regions and subsequently processing windows, each validated and optimized while holding the other fixed. The resulting constrained Pareto front combines feasible candidates from both stages.}
    \label{fig:generator}
\end{figure}

Starting with an anchor alloy to redesign, it is evaluated with the predictor, and its predicted properties become the baseline values in the objective (Eq.~\ref{eq:problem}). Because composition largely determines cost while processing can recover strength, the generator first decides what the alloy is made of, then how it is processed (Fig.~\ref{fig:generator}).

In the composition stage, the client LLM decides which elements to change and over what range. It proposes several search regions, each bounding a subset of elements, while the remaining elements and the processing route stay at the anchor's values. Each region is checked for consistency with the anchor, clipped to user-specified bounds, and searched with the optimizer. Candidates that fail the validator are discarded and replaced, while those that pass are scored through the objective. The result is a composition-stage front spanning the cost--strength trade-off, from which the best candidate for each objective is taken as a representative.

Since cost reduction often comes at the expense of strength, the processing stage attempts to recover it. For each representative composition, the client LLM proposes a route structure, optionally adding or removing steps, along with search windows for parameters such as temperature and duration. The optimizer then tunes these routes within the windows with the chemistry fixed. Because the predictor reads processing both as structured features and as text, each searched route is stored in a fixed data structure and rendered back into text with a fixed template, so that both representations describe the same route.

Through alternating optimization of composition and processing, ReForge searches for lower-cost designs while refining routes to retain mechanical properties. The framework returns a constrained Pareto front over all feasible candidates from both stages, together with the client LLM's stated reasoning, the yield of each region and route, and rejected candidates. This record is kept across rounds, so that later proposals can take earlier results into account.

\subsection{Agentic Integration}

\begin{table}[tb]
    \caption{Selected tools exposed by the ReForge MCP servers.}
    \label{tab:tools}
    \centering
    \small
    \begin{tabular}{p{0.24\linewidth}p{0.13\linewidth}p{0.55\linewidth}}
    \hline
    \textbf{Tool} & \textbf{Server} & \textbf{Description} \\
    \hline
    \texttt{predict} & Predictor & Predicts YS, UTS, and elongation with uncertainty measures \\
    \texttt{check\_design} & Predictor & Checks the validity of a supplied alloy design \\
    \texttt{alloy\_cost} & Predictor & Estimates raw-material cost (USD/kg) using fixed elemental prices \\
    \hline
    \texttt{design\_settings} & Generator & Configures search strategy, budget, and user-defined constraints \\
    \texttt{start\_design} & Generator & Evaluates the anchor and requests composition search regions \\
    \texttt{search\_composition} & Generator & Optimizes compositions with processing fixed and identifies representatives for refinement \\
    \texttt{search\_process} & Generator & Optimizes proposed processing routes with composition fixed \\
    \texttt{design\_front} & Generator & Returns the feasible Pareto front of the session \\
    \hline
    \end{tabular}
\end{table}

\begin{figure}[t]
    \centering
    \includegraphics[width=0.6\linewidth]{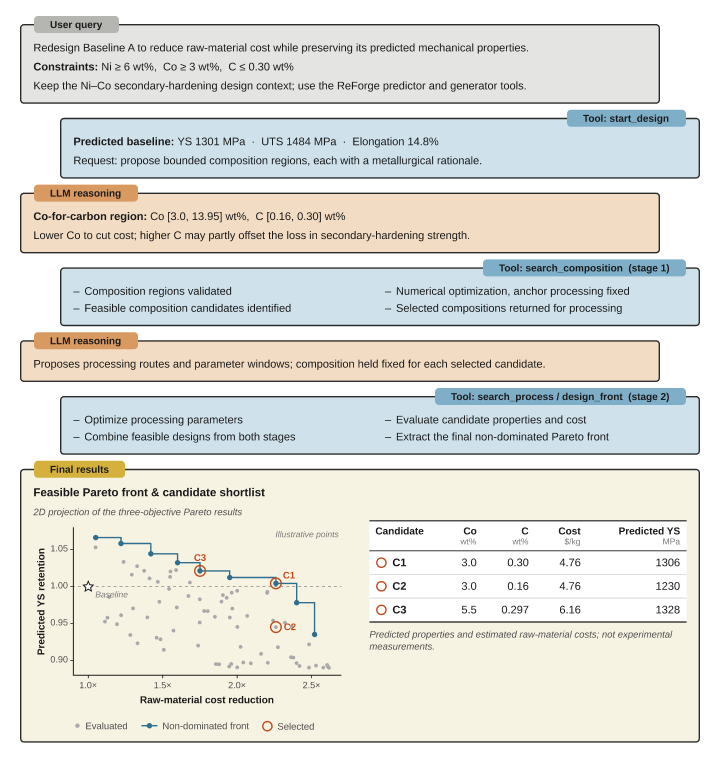}
    \caption{Schematic example design session for a Ni--Co secondary-hardening anchor, showing the user query, tool calls, an LLM-proposed composition region with its rationale, and the resulting Pareto front and shortlist.}
    \label{fig:prompt}
\end{figure}

To let the client LLM drive this workflow, the computational tools are exposed through the Model Context Protocol (MCP)~\cite{anthropic2024mcp} as two servers in Table~\ref{tab:tools}. The predictor server returns property predictions with uncertainty measures and cost, and the generator server runs the two-stage search above, keeping a session record of the anchor, the client LLM's proposals, and previously evaluated candidates. Throughout a session, the client LLM can also query the predictor server directly. No generative language model runs on either server, so every property estimate the client LLM sees is computed rather than generated. Fig.~\ref{fig:prompt} illustrates a complete session.

In terms of these tools, a design session consists of four steps: (i) the user supplies an anchor alloy, which the generator server scores with the predictor server to set up the objective; (ii) the client LLM proposes several composition regions, each with a written rationale, which the generator server validates and searches with the route fixed; (iii) for each representative composition, the client LLM proposes processing windows that the generator server searches; and (iv) the generator server returns the constrained Pareto front over all feasible candidates in the session. After each round, the client LLM inspects the current front together with the yield of each region and route, which it can take into account in later proposals.

\section{Results}
\label{sec:results}

\subsection{Predictor Performance}
\label{subsec:predictor_res}

We first examine the predictor's accuracy on the curated high-strength dataset using $K$-fold cross-validation, with $K=5$ and folds split by source such that all observations from the same source fall within a single fold. Since ReForge is intended to evaluate unseen alloy designs, potentially outside the training distribution, source-grouped validation provides a more realistic assessment of its predictive performance. Under a random five-fold split, the predictor model achieves mean absolute errors (MAEs) of 71.6 MPa for YS, 77.1 MPa for UTS, and 1.48 percentage points for El, with corresponding $R^2$ values of 0.86, 0.89, and 0.65. Under source-grouped cross-validation, MAEs increase to 182.4 MPa, 181.2 MPa, and 2.75 percentage points, while $R^2$ decreases to 0.52, 0.63, and 0.21, respectively. This gap arises because random splits provide an optimistic estimate of predictive performance, unrepresentative of out-of-distribution predictions \cite{ijcai2026p1000, segal2025known, antoniuk2025boom}. Thus, we report source-grouped validation as a more rigorous assessment of the predictor.

\begin{table}[tb]
\centering
\small
\setlength{\tabcolsep}{4pt}
\caption{Predictor accuracy under source-grouped five-fold cross-validation. Best value in each column in bold. }
\label{tab:predictor}
\begin{tabular}{lcccccc}
\hline
 & \multicolumn{2}{c}{YS (MPa)} & \multicolumn{2}{c}{UTS (MPa)} & \multicolumn{2}{c}{El (\%)} \\
Model & MAE & MAPE & MAE & MAPE & MAE & MAPE \\
\hline
\multicolumn{7}{l}{\textit{Baseline regressors, same inputs}} \\
XGBoost & 196.2$\pm$39.3 & 16.2$\pm$3.2 & 224.5$\pm$71.6 & 14.8$\pm$6.6 & 3.25$\pm$0.94 & 32.5$\pm$14.7 \\
LightGBM & 194.5$\pm$44.9 & 15.7$\pm$2.8 & 243.1$\pm$65.2 & 15.9$\pm$7.0 & 3.25$\pm$0.74 & 32.2$\pm$11.2 \\
CatBoost & 205.9$\pm$41.4 & 16.2$\pm$3.0 & 204.6$\pm$66.8 & 12.7$\pm$3.6 & 3.30$\pm$0.72 & 34.3$\pm$12.6 \\
RF & 194.0$\pm$70.6 & 16.3$\pm$7.6 & 201.9$\pm$49.9 & 13.4$\pm$4.7 & 3.22$\pm$0.89 & 32.2$\pm$12.4 \\
\hline
\multicolumn{7}{l}{\textit{Published models, composition only}} \\
MODNet & 229.7$\pm$76.0 & 20.7$\pm$9.0 & 203.5$\pm$57.7 & 13.7$\pm$5.8 & 3.30$\pm$0.82 & 30.2$\pm$10.3 \\
CrabNet & 244.9$\pm$34.1 & 20.4$\pm$4.3 & 237.8$\pm$33.5 & 16.2$\pm$3.5 & 3.36$\pm$0.71 & 32.7$\pm$10.3 \\
\hline
\multicolumn{7}{l}{\textit{ReForge Predictor}} \\
Comp only & 187.9$\pm$56.9 & 15.9$\pm$5.9 & 191.1$\pm$31.6 & 12.8$\pm$3.6 & 3.02$\pm$0.85 & 31.3$\pm$13.4 \\
Proc only & 253.2$\pm$43.1 & 19.9$\pm$4.1 & 262.3$\pm$42.2 & 16.3$\pm$2.3 & 2.94$\pm$0.94 & 30.2$\pm$12.6 \\
Proc + Text & 222.5$\pm$61.7 & 17.7$\pm$3.7 & 244.6$\pm$62.1 & 15.6$\pm$4.0 & 3.03$\pm$0.58 & 30.6$\pm$9.2 \\
Comp + Proc & 214.0$\pm$43.1 & 17.1$\pm$4.7 & 188.6$\pm$32.0 & 11.8$\pm$1.5 & \textbf{2.67$\pm$0.83} & \textbf{28.3$\pm$12.2} \\
Full, pretrain only & 419.0$\pm$156.6 & 27.4$\pm$7.8 & 408.4$\pm$178.2 & 22.8$\pm$8.3 & 4.36$\pm$1.70 & 45.7$\pm$16.1 \\
Full, fine-tune only & 241.6$\pm$86.9 & 21.0$\pm$9.8 & 279.4$\pm$76.9 & 20.0$\pm$8.7 & 3.17$\pm$0.49 & 30.1$\pm$7.3 \\
\textbf{Deployed} & \textbf{182.4$\pm$24.8} & \textbf{14.9$\pm$1.7} & \textbf{181.2$\pm$37.9} & \textbf{11.3$\pm$1.8} & 2.75$\pm$0.61 & 29.1$\pm$10.6 \\
\hline
\end{tabular}
\end{table}

Table~\ref{tab:predictor} compares the agent's predictor against conventional regression models under the same composition, processing, and text features, and against published composition-only models, MODNet~\cite{debreuck2021modnet} and CrabNet~\cite{wang2021crabnet}. ReForge's predictor achieves the lowest MAE among all baselines for all three targets, and the lowest MAE and MAPE overall for YS and UTS, although the margin of improvement is limited in some cases. Its performance also shows relatively lower variation across folds, suggesting more stable predictive accuracy across different regions. The last block of Table~\ref{tab:predictor} shows the ablation of the predictor, showing that removing pretraining on the patent corpus degrades accuracy.

\begin{figure}[tb]
    \centering
    \includegraphics[width=0.8\linewidth]{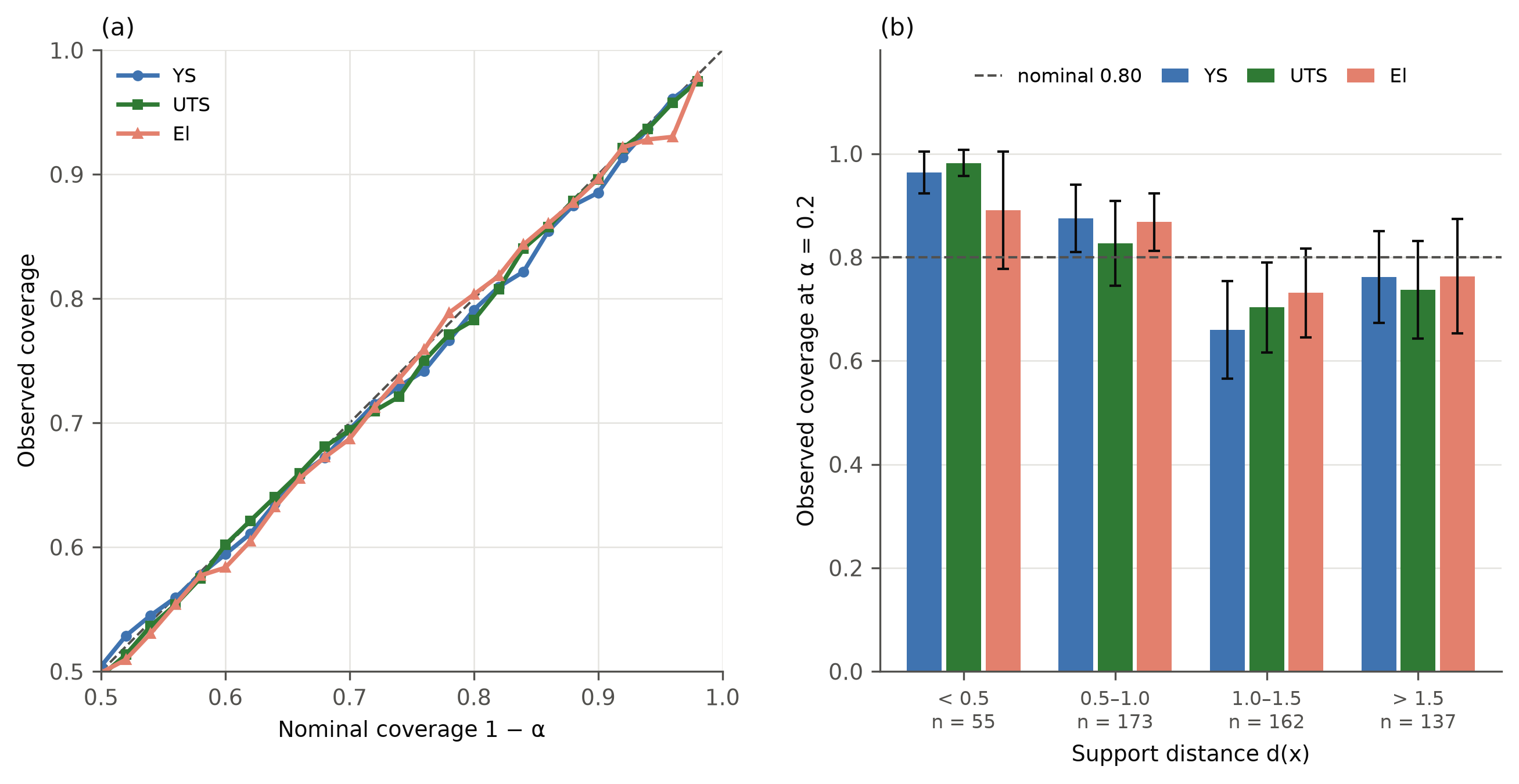}
    \caption{Coverage of the CV+-based one-sided lower bound, under source-grouped cross-validation. (a) Observed vs. nominal coverage for YS, UTS, and elongation; dashed line is ideal. (b) Coverage at the 0.80 operating point by support distance $d(x)$ to the fold’s training rows. Error bars are 95\% Wilson intervals, and $n$ is the number of UTS rows per bin. }
    \label{fig:coverage}
\end{figure}

To examine the reliability of our uncertainty estimates, Fig.~\ref{fig:coverage} reports the empirical coverage of the lower prediction bounds under source-grouped cross-validation. For each held-out observation, the bound is constructed using its out-of-fold prediction and out-of-fold residuals from all other sources. The bound is well calibrated overall, with observed coverage of 0.79, 0.78, and 0.80 for YS, UTS, and elongation. However, coverage is not uniform for observations with support distance $d(\mathbf{x})$ above 1.0 as it falls below 0.80, which motivates gating candidates by support distance during search. Full results, including $R^2$, RMSE, and the random-split tests, are given in Supplementary~\ref{si:pred_results}.

\subsection{Generator Performance}
\label{subsec:generator_res}

\begin{figure}[tb]
    \centering
    \includegraphics[width=0.8\linewidth]{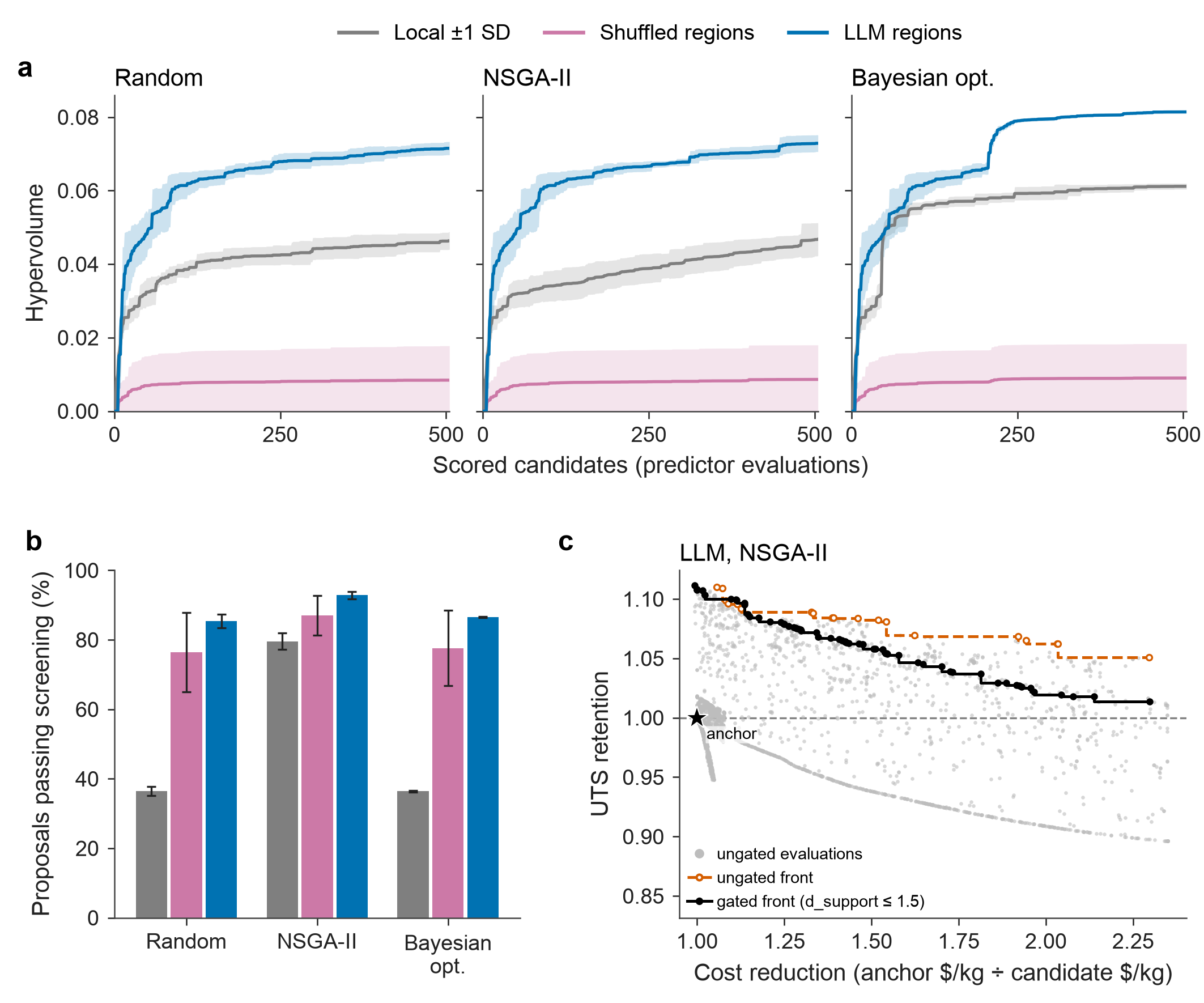}
    \caption{Search performance on AF-1410: (a) feasible hypervolume vs.\ scored candidates for the local (gray), LLM-proposed (blue), and shuffled (pink) search spaces (b) share of proposals passing validator screening, and (c) Pareto fronts from one LLM-guided NSGA-II run with the support gate disabled, comparing the front over all evaluations (ungated) with the front over candidates with $d(\mathbf{x}) \le 1.5$ (gated).}
    \label{fig:fig_optimizer}
\end{figure}

We next evaluate how effectively the generator searches for candidates and the LLM's contribution in a controlled experiment using AF-1410 steel. The anchor alloy has an estimated raw-material cost of \$8.80 per kilogram under our fixed reference, dominated by its nickel and cobalt content. We restrict compositions to Ni $\geq 6$, Co $\geq 3$, and C $\leq 0.30$ wt\% to keep the search within approximate bounds of Ni--Co secondary-hardening steels. We also fix the processing route to that of the anchor such that this experiment isolates the composition stage.

We compare three optimizers (random sampling, NSGA-II, and Bayesian optimization) across three search spaces. First, the local space varies each element by $\pm$1 corpus standard deviation around the anchor, representing search without LLM guidance. Second, the LLM proposes five regions, each optimized independently with one-fifth of the budget. Third, to test the validity of LLM reasoning, we also draw randomized shuffled regions. As a control, each LLM region was paired with a shuffled box of equal size: the same number of bounded elements and the same window widths (in corpus-spread units), but assigned to randomly chosen elements in random order and randomly positioned around the anchor. The shuffled boxes therefore search the same volume as the LLM regions, but in random directions. Shuffled boxes that failed validator screening were redrawn, and each search space was explored with all three optimizers under a fixed budget of validated candidates, repeated over multiple seeds.

As shown in Fig.~\ref{fig:fig_optimizer}, the choice of search region matters more than how it is searched. Specifically, LLM-proposed regions reach the highest feasible hypervolume under every optimizer, and even random sampling within these regions outperforms Bayesian optimization in the local space. Staying within the training data does not explain this advantage, because shuffled regions of the same size pass the support gate nearly as often but reach only about one-eighth of the hypervolume. This gap therefore reflects the LLM's domain reasoning about where to search rather than the size of the region it proposes or its proximity to the training data. Detailed results and other experiments are in SI~\ref{si:gen_results}. 

\subsection{Experimental Case Study}

To examine whether this trade-off translates to fabrication, we cast one redesign for each of four high-strength steels and measured their hardness as a preliminary validation. We selected a single example of USAF-96~\cite{abrahams2019usaf}, Eglin steel~\cite{dilmore2009eglin}, PH 13-8 Mo (H950 condition)~\cite{hightemp_ph138mo}, and AerMet 100~\cite{carpenter_aermet100} as anchor alloys, spanning quenched-and-tempered, precipitation-hardening, and Ni–Co secondary-hardening families. The anchors' processing routes were simplified to improve feasibility and reproducibility under small-scale casting conditions.

\begin{table*}[tb]
\centering
\caption{Anchor alloys and cast ReForge designs. Compositions in wt\% (Fe balance), with elements changed by the agent in bold; unlisted elements are given in Supplementary Table~\ref{tab:si_cast}. Cost uses USGS 2026 prices, and the ratio is $C(\mathbf{x}_a)/C(\mathbf{x})$. Predictions are ensemble means with the CV+ one-sided 80\% lower bound in parentheses.}
\label{tab:candidates}
\footnotesize
\setlength{\tabcolsep}{3pt}
\resizebox{\textwidth}{!}{%
\begin{tabular}{@{}l l ccccccccc rc ccc@{}}
\toprule
 & & \multicolumn{9}{c}{Composition (wt\%)} & \multicolumn{2}{c}{Cost} & \multicolumn{3}{c}{Predicted, mean ($L$)} \\
\cmidrule(lr){3-11}\cmidrule(lr){12-13}\cmidrule(l){14-16}
Anchor & Design & C & Mn & Si & Cr & Ni & Co & Mo & W & V & \$/kg & Ratio & YS  & UTS  & El (\%) \\
\midrule
\multirow{2}{*}{USAF-96}
 & anchor   & 0.28 & 0.62 & 0.96 & 2.52 & 0.95 & -- & 0.91 & -- & 0.06 & 0.90 & -- & 1376 (1246) & 1665 (1557) & 12.4 (9.7) \\
 & proposed & \textbf{0.30} & \textbf{0.94} & \textbf{0.99} & \textbf{2.84} & \textbf{0.60} & -- & \textbf{0.37} & -- & \textbf{0} & 0.57 & 1.58 & 1343 (1183) & 1680 (1562) & 12.1 (9.4) \\
\addlinespace
\multirow{2}{*}{Eglin}
 & anchor   & 0.28 & 0.74 & 1.00 & 2.75 & 1.03 & -- & 0.36 & 1.17 & 0.06 & 1.21 & -- & 1385 (1224) & 1711 (1586) & 13.0 (10.1) \\
 & proposed & 0.28 & 0.74 & 1.00 & \textbf{3.02} & \textbf{0} & -- & 0.36 & \textbf{0} & \textbf{0} & 0.48 & 2.53 & 1395 (1232) & 1733 (1600) & 12.7 (10.0) \\
\addlinespace
\multirow{2}{*}{PH 13-8 Mo}
 & anchor   & 0.05 & 0.10 & 0.10 & 12.75 & 8.00 & -- & 2.25 & -- & -- & 2.97 & -- & 1240 (1087) & 1529 (1397) & 14.0 (10.9) \\
 & proposed & 0.05 & 0.10 & 0.10 & 12.75 & 8.00 & -- & \textbf{0.89} & -- & -- & 2.27 & 1.30 & 1099 (967) & 1341 (1213) & 14.6 (11.8) \\
\addlinespace
\multirow{2}{*}{AerMet 100}
 & anchor   & 0.23 & -- & -- & 3.10 & 11.10 & 13.40 & 1.20 & -- & -- & 8.71 & -- & 1571 (1398) & 1844 (1690) & 13.1 (9.9) \\
 & proposed & \textbf{0.34} & \textbf{0.88} & \textbf{1.08} & \textbf{2.20} & \textbf{2.93} & \textbf{2.16} & \textbf{1.04} & -- & -- & 2.23 & 3.90 & 1614 (1458) & 1911 (1779) & 11.3 (8.6) \\
\bottomrule
\end{tabular}}
\end{table*}

For each anchor, we selected a single candidate for fabrication. Candidates recommended by the agent were screened using CALPHAD calculations at their proposed austenitizing and tempering temperatures. Among those that passed, we selected the design offering the best balance of cost reduction, strength retention, and predicted elongation, subject to laboratory and budget constraints. Specifically, each design was cast as a nominally 30g button by induction melting, heat-treated along the selected route, and measured for Rockwell C hardness on a ground flat face. The compositions charged into the crucible differed slightly from the nominal designs, with details in Supplementary~\ref{si:exp}. 

Across the four anchors, as shown in Table~\ref{tab:candidates}, the agent follows a general pattern of reducing costly elements (Co, Ni, Mo, W, V), which are compensated with inexpensive hardenability sources (Mn, Cr, Si, and C). Main processing steps were kept in place, but specific temperatures and durations were adjusted. Specifically, aging or tempering temperatures were lowered in all four designs, and austenitizing temperatures were raised in three of them (USAF-96, Eglin, and AerMet 100) to recover the strength lost from the composition changes. For AerMet 100, the agent noted that its proposed design may no longer be a Ni–Co secondary-hardening steel, despite the constraint to remain one. 

\begin{figure}[tb]
    \centering
    \includegraphics[width=0.8\linewidth]{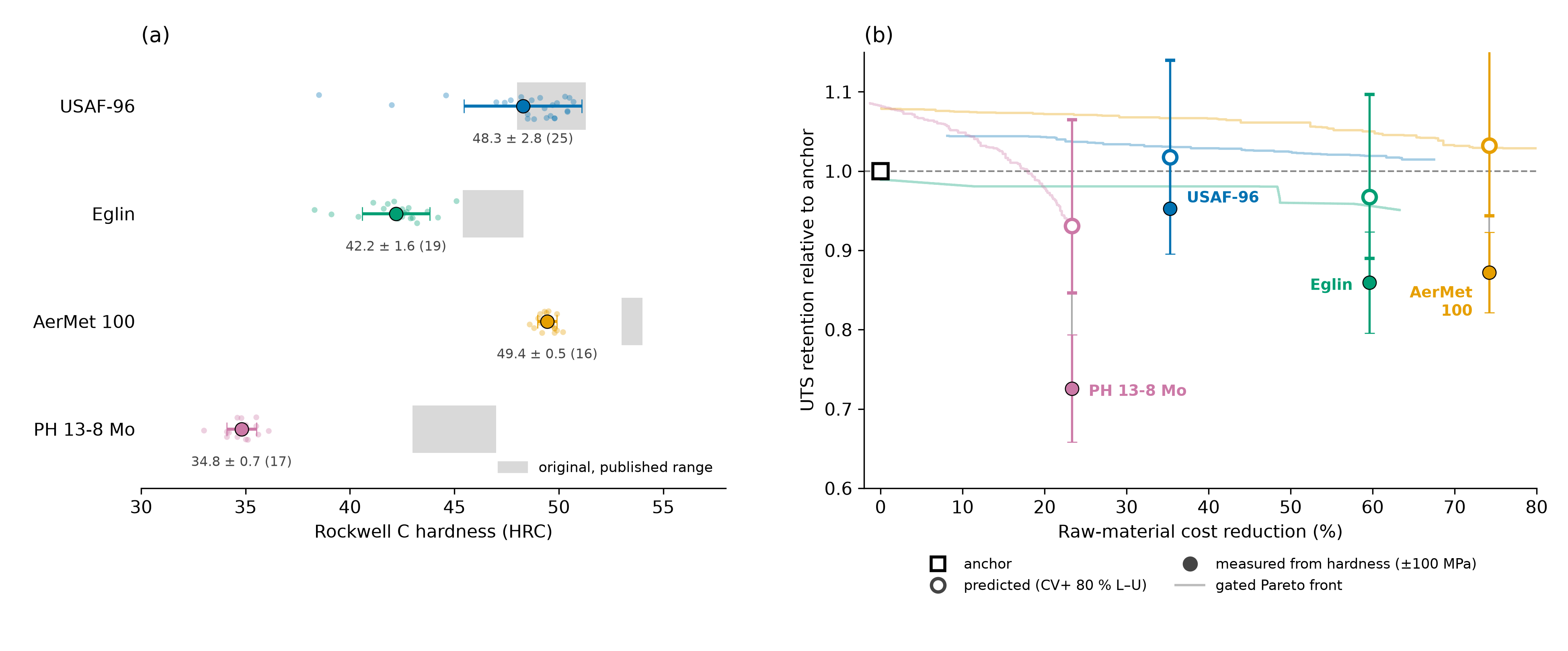}
    \caption{Experimental validation of the four cast redesigns. (a) Measured Rockwell C hardness of each design against the published range for its anchor alloy (gray). (b) UTS retention versus raw-material cost reduction. Filled points show the design's UTS converted from hardness, relative to the UTS converted from the midpoint of the anchor's published hardness range; open points show predictions; lines show each anchor's Pareto front.}
    \label{fig:casted}
\end{figure}

When converting each button's hardness to UTS using ASTM A370, and applying the same conversion to the midpoint of each anchor's published hardness range, retention ranged from 73\% to 95\% of the anchor's estimated strength. Fig.~\ref{fig:casted} shows each design's measured hardness against its anchor's published range, along with the resulting UTS retention plotted against cost reduction. Specifically, the USAF-96 design retained the most (95\%, within its anchor's published hardness range), and the PH 13-8 Mo design the least (73\%). The two extremes are consistent with support distance where the USAF-96 design lay closest to the training data ($d = 0.62$) and retained the most strength, while the PH 13-8 Mo design sat at the gate threshold ($d = 1.50$) and retained the least. This suggests that the support distance was a useful indicator of how far a prediction can be trusted, and its use as a constraint during generation restricts unstable extrapolation. We note that across all four designs, the hardness-derived UTS estimates fell below the predictions, so we treat the predictor as a tool for ranking candidates rather than for estimating their absolute strength. Full prompts, computational costs, and the LLM's rationales are given in Supplementary~\ref{si:agent_prompt}. 

Overall, three of the four designs retained most of their anchor's strength at a significantly lower raw-material cost. Notably, each anchor was tested with a single cast candidate, rather than through the conventional metallurgical workflow of repeated fabrication rounds for multiple candidates. This highlights the potential of ReForge to accelerate alloy design by narrowing a large search space to a small set of promising candidates that satisfy multiple constraints, reducing the need for repeated experimental iterations.

\section{Discussion} 

We presented ReForge, an agentic framework that redesigns high-strength steels for lower material cost while retaining their mechanical performance. The agent utilizes LLM reasoning to propose search regions, within which candidates are generated and evaluated through the optimizer and predictor pipeline. The predictor is pretrained on patents and fine-tuned on ultra-high-strength steels, while the optimization stage searches these regions through genetic or Bayesian multi-objective algorithms. To maintain reliability, a validator screens candidates for metallurgical feasibility, a support gate limits them to regions near the predictor's training data, and the objective uses CV+-based lower bounds to maintain conservative cost--strength trade-offs. In this way, the language model contributes domain reasoning about where to search, while every candidate is generated, validated, and evaluated through numerical tools.

Our results have shown that the learned predictor achieves lower error than conventional models under source-grouped cross-validation. We have also shown that LLM-guided search attains higher feasible hypervolume than both local search and shuffled regions under the same budget, highlighting the value of LLM-guided search directions rather than region size or optimizer choice. In parallel, uncertainty measures discourage the optimizer from exploring regions with limited predictive reliability. In experimental fabrication, three of four cast redesigns retained most of their anchor's estimated tensile strength at substantially lower raw-material cost. Ultimately, this has demonstrated that the synchronization of language models and independent, uncertainty-aware numerical tools can accelerate cost-effective alloy discovery. 

\section{Open Challenges and Future Work} 

One of the core challenges was the performance of the predictor for some regions of high-strength steels under source-grouped cross-validation. This reflects the broader challenge of out-of-distribution prediction and uncertainty quantification in materials machine learning~\cite{segal2025known, antoniuk2025boom}. Thus, we aim to explore more ways in improving the predictor's generalization. Because the alloys were tested in a limited setting, our experimental validation remains preliminary, and we aim to expand it with tensile tests to obtain direct measurements of the three mechanical properties.

\section{Technology Use Disclosure}
We used ChatGPT and Claude web versions to help with language refinement, grammar, and formatting, and to help debug code. The authors have carefully reviewed, verified, and approved all content to ensure accuracy and integrity.

\section{Data and Software Availability} Dataset and code will be available upon request.

\newpage 

\bibliographystyle{abbrvnat}
\bibliography{references}

\clearpage
\begin{center}
  {\Large\bfseries Supporting Information}\\[10pt]
\end{center}
\vspace{12pt}

\setcounter{section}{0}
\setcounter{figure}{0}
\setcounter{table}{0}
\setcounter{equation}{0}
\setcounter{lstlisting}{0}
\renewcommand{\theHsection}{S\arabic{section}}
\renewcommand{\theHfigure}{S\arabic{figure}}
\renewcommand{\theHtable}{S\arabic{table}}
\renewcommand{\theHequation}{S\arabic{equation}}
\renewcommand{\theHlstlisting}{S\arabic{lstlisting}}
\renewcommand{\thesection}{S\arabic{section}}
\renewcommand{\thetable}{S\arabic{table}}
\renewcommand{\thefigure}{S\arabic{figure}}
\renewcommand{\theequation}{S\arabic{equation}}
\renewcommand{\thelstlisting}{S\arabic{lstlisting}}
\noindent The Supporting Information Section is organized as follows: Section~\ref{si:data} describes how the patent corpus was extracted and filtered. Section~\ref{si:implementation} gives the predictor architecture, training settings, baselines, and full predictor metrics. Section~\ref{si:validator} lists the validator rules. Section~\ref{si:optgen} gives the optimizer settings and the full results of the search-space comparison. Section~\ref{si:agent} describes the agent configuration, prompts, redesign cases, and token usage. Section~\ref{si:exp} reports the cast compositions and hardness measurements for the experimental case study.
\vspace{8pt}

\section{Data}
\label{si:data}

Observations were extracted from patent full text with GPT-5.4 mini (OpenAI Batch API, medium reasoning effort). Each request took a patent ID and its cleaned full-text XML and returned structured JSON validated against a fixed schema, using approximately 49.3M input and 25.9M output tokens. Table~\ref{tab:si_funnel} shows the patent corpus setting and how it was constructed. Table~\ref{tab:si_rules} lists the filtering and consistency rules. Each observation records the composition, a processing description, reported mechanical properties, and test conditions. 

\begin{table}[H]
\centering
\small
\caption{Patent corpus construction. Full-text XML was retrieved only for grants from 2002 onward; the 340 earlier grants that passed screening were not processed. Patents that are also curated fine-tuning sources were removed from the pretraining corpus.}
\label{tab:si_funnel}
\begin{tabular}{p{0.62\linewidth}rr}
\toprule
Stage & Patents & Observations \\
\midrule
USPTO grants under CPC C22C38 (1976--2025) & 10,107 & -- \\
Passed abstract and full-text keyword screening & 2,154 & -- \\
Granted 2002 or later; full-text XML retrieved and cleaned & 1,814 & -- \\
Extracted by the LLM without error & 1,807 & -- \\
With at least one valid inventive observation & 1,370 & 28,467 \\
Fe $\geq$ 70 wt\%, converted to wt\%, capped at 14 per patent & 1,049 & 10,719 \\
After value cleaning, route-quality, and room-temperature filters & 1,010 & 10,236 \\
\textbf{Pretraining corpus} (curated sources removed) & \textbf{995} & \textbf{10,122} \\
\bottomrule
\end{tabular}
\end{table}

\begin{table}[H]
\centering
\small
\caption{Data filtering and consistency rules, in the order applied.}
\label{tab:si_rules}
\begin{tabular}{p{0.18\linewidth}p{0.74\linewidth}}
\toprule
Stage & Rule \\
\midrule
Extraction & Fe-based steels only; inventive examples only, with comparative and reference rows excluded; measured values only, with no claim ranges, targets, or derived values; elongation in percent; observations with ambiguous sample linkage omitted. \\
Validation & Element labels, units, and property names normalized through alias
  tables; compositions with missing or non-dominant Fe, invalid units, or compound
  labels rejected; properties whose name or unit does not match YS, UTS, or
  elongation dropped; identical compositions and processes merged; observations
  with a broken link or no valid property removed; conflicting values for one
  sample resolved to a single value (427 cases). \\
Corpus & Fe $\geq$ 70 wt\%; atomic-percent and ppm compositions converted to
  wt\%; at most 14 observations per patent. \\
Cleaning (after route extraction) & Non-numeric entries parsed (trace, residual,
  and n.d.\ as 0; $<x$ and ``$x$ max'' as $x/2$; ranges as midpoint); YS below
  450\,MPa and UTS below 550\,MPa cleaned; rows removed if the route had fewer than
  three steps, described a weld procedure, was missing or a bare list of numbers,
  had every target cleared, or exactly duplicated another row; steelmaking steps
  (melting, smelting, refining, degassing, casting) removed from routes, and routes
  then left with fewer than three steps or no primary step dropped;
  room-temperature tensile tests only. \\
\bottomrule
\end{tabular}
\end{table}

A second LLM pass (GPT-5.4, low reasoning effort, Batch API) converted each processing description into an ordered sequence of operations with parameters
(Table~\ref{tab:si_routes}). Total of input tokens were approximately 2.73M, and output tokens were 3.09M. A deterministic checker compared every extracted
number with its source text. In the first batch of 1,000 routes, every extracted
number was found in its source row; the checker also flagged 3,481 source
quantities not carried into a route (possible omissions) and 656 numbers found
in the row but outside the clause naming their operation. We apply the same process to the fine-tuning dataset. 
\begin{table}[H]
\centering
\footnotesize
\setlength{\tabcolsep}{4pt}
\caption{Route operations and their commonly reported parameters (in at least
10\% of an operation's steps). $T$: temperature; $T_\mathrm{end}$: end
temperature; $t$: duration.}
\label{tab:si_routes}
\begin{tabular}{@{}ll@{}}
\toprule
Operation & Parameters \\
\midrule
Holding, normalizing, homogenizing, tempering, aging & $T$, $t$ \\
Austenitizing & $T$, $t$, $T_\mathrm{end}$ \\
Heating & $T$, $T_\mathrm{end}$, $t$, rate \\
Annealing & $T$, $t$, $T_\mathrm{end}$, rate, atmosphere \\
Quenching & Medium, $T$, $T_\mathrm{end}$, rate, $t$ \\
Cooling & $T_\mathrm{end}$, rate, medium, $T$ \\
Rolling & Regime, reduction, stage, $T$, $T_\mathrm{end}$ \\
Forging & Regime, $T$ \\
Other (coiling, pickling, galvanizing, surface treatment, etc.) & Label only \\
\bottomrule
\end{tabular}
\end{table}

\section{Predictor Implementation and Results}
\label{si:implementation}

\subsection{Predictor}
\label{si:pred}

In this section, we explain the model parameter configurations for the predictor model and its details. Table~\ref{tab:si_arch} gives the layer sizes of each input tower, the trunk,
and the regression heads. Specifically, the model's each hidden layer is Linear--BatchNorm--GELU--Dropout ($p = 0.2$). Composition is scaled by the
standard deviation of nonzero values, with Fe as balance. Process features (268) comprises 86 one-hot indicators (operation types at
key route positions, cooling and quench media, rolling stage, and annealing
atmosphere), 110 numeric features (76 summaries of temperatures, durations, rates, reductions, and pass counts; 25 operation counts including route length; and 9 binary indicators for common operation sequences), and 72 indicators
flagging parameters that are missing, either unreported in the source or absent
because the route lacks that operation. Text
embeddings come from the frozen adapted encoder, using masked mean and max
pooling (1,536 dimensions), and are standardized and projected onto 128 principal components fitted on each fold's training rows.

\begin{table}[H]
\centering
\small
\caption{Predictor architecture.}
\label{tab:si_arch}
\begin{tabular}{lccr}
\toprule
Module & Input & Layers & Parameters \\
\midrule
Composition tower & 33 & 33--128--64 & 12,992 \\
Process tower & 268 & 268--128--64 & 43,072 \\
Text tower & 128 & 128--256--64 & 50,112 \\
Trunk & 192 & 192--64 & 12,480 \\
Heads ($\times$3: YS, UTS, El) & 64 & 64--64--1 & 13,059 \\
\midrule
Total & & & 131,715 \\
\bottomrule
\end{tabular}
\end{table}

\paragraph{Training objective.}
Each target is transformed and then standardized with the mean $\mu_t$ and
standard deviation $\sigma_t$ of the fold's training rows:
\begin{equation}
  z_{it} = \frac{g_t(y_{it}) - \mu_t}{\sigma_t},
  \qquad
  g_{\mathrm{YS}}(y) = g_{\mathrm{UTS}}(y) = \log y,
  \quad
  g_{\mathrm{El}}(y) = \sqrt{y}\,.
  \label{eq:si_targets}
\end{equation}
For a minibatch $B$, the loss is the masked Huber loss of Eq.~\ref{eq:loss} in the main
text ($\delta = 1$), with each property normalized by its total label weight
in the training set $\mathcal{D}$ rather than in the batch:
\begin{equation}
  \mathcal{L}_B = \frac{1}{3} \sum_{t \in \{\mathrm{YS},\,\mathrm{UTS},\,\mathrm{El}\}}
  \frac{\sum_{i \in B} w_i\, m_{it}\, \ell_\delta\!\left(\hat z_{it} - z_{it}\right)}
       {\sum_{i \in \mathcal{D}} w_i\, m_{it}} .
  \label{eq:si_loss}
\end{equation}
Sample weights are uniform during pretraining. During fine-tuning, each row is
weighted by the inverse square root of the number of training rows $n_s$ from
its source $s$, rescaled to average 1 over the fold's fine-tuning rows:$w_i \propto n_{s(i)}^{-1/2}.$ Table~\ref{tab:si_train} lists the remaining training settings.

\begin{table}[H]
\centering
\small
\caption{Predictor training. Targets are $\log$ YS, $\log$ UTS, and
$\sqrt{\text{El}}$, standardized on each fold's training rows. The loss is a
masked multi-task Huber loss ($\delta = 1$).}
\label{tab:si_train}
\begin{tabular}{lll}
\toprule
Setting & Stage 1: pretraining & Stage 2: fine-tuning \\
\midrule
Data & 10,122 patent observations & Fold's curated training rows \\
Initialization & Random & Stage-1 weights, all layers trainable \\
Optimizer & \multicolumn{2}{l}{AdamW, learning rate $10^{-3}$, weight decay $10^{-4}$, batch 128} \\
Epochs & \multicolumn{2}{l}{At most 400; early stopping with patience 50, best weights restored} \\
Validation split & 15\% of sources & 25\% of rows \\
Sample weights & Uniform & $1/\sqrt{n}$ per source \\
Seeds & \multicolumn{2}{l}{3 per fold; deployed ensemble of 5 folds $\times$ 3 seeds} \\
\bottomrule
\end{tabular}
\end{table}

\paragraph{Encoder adaptation and baselines.}
Before predictor training, the text encoder was adapted to the patent
processing text by continued masked-language-model training, with details in Table~\ref{tab:si_mlm}. Table~\ref{tab:si_baselines} lists the baseline
settings (Tree, ridge, and random-forest use the same inputs, two-stage schedule, validation splits, and sample weights as the predictor, with one model per target and three seeds). MODNet and CrabNet take composition only, as atomic fractions. 

\begin{table}[H]
\centering
\small
\caption{Continued masked-language-model adaptation of the text encoder. The
adapted encoder is frozen in all predictor training.}
\label{tab:si_mlm}
\begin{tabular}{ll}
\toprule
Setting & Value \\
\midrule
Base model & SteelBERT (DeBERTa-v2) \\
Corpus & Patent processing text, 80/10/10 train/validation/test \\
Mask probability & 0.20 \\
Optimizer & Learning rate $7\times10^{-6}$, weight decay 0.05, batch 16, fp16 \\
Epochs & 25, early stopping on validation loss \\
Test perplexity & 2.38 \\
\bottomrule
\end{tabular}
\end{table}

\begin{table}[H]
\centering
\small
\caption{Baseline model settings.}
\label{tab:si_baselines}
\begin{tabular}{lp{0.68\linewidth}}
\toprule
Model & Settings \\
\midrule
XGBoost & Learning rate 0.05, depth 6, row and column subsampling 0.8;
  up to 3,000 $+$ 1,000 rounds, early stopping 50 \\
LightGBM & Learning rate 0.05, 63 leaves, feature and bagging fraction 0.8;
  up to 3,000 $+$ 1,000 rounds, early stopping 50 \\
CatBoost & Learning rate 0.05, depth 6; 3,000 $+$ 1,000 iterations,
  early stopping 50 \\
Ridge & $\alpha$ selected on validation from $10^{-2}$ to $10^{4}$; stage 2
  fitted to stage-1 residuals \\
Random forest & 500 trees, 33\% of features per split; stage 2 fitted to
  stage-1 residuals \\
MODNet & v0.4.5; matminer composition features, 64 selected per fold and
  target; Adam, learning rate $10^{-3}$, at most 400 epochs \\
CrabNet & v2.0.8; default architecture and training schedule \\
\bottomrule
\end{tabular}
\end{table}

\subsection{Predictor Results}
\label{si:pred_results}

Table~\ref{tab:si_predictor_ys}, \ref{tab:si_predictor_uts}, and \ref{tab:si_predictor_el} show the predictor metrics under source-grouped five-fold cross-validation where the standard deviation is from the pooled held-out rows. For comparison, Table~\ref{tab:si_predictor_random} reports the same metrics under a random row-level split. Note for pretrain-only and fine-tune-only rows, the deployed recipe re-run on the deployed folds with stage 2 or stage 1 removed. 
\begin{table}[H]
\centering
\small
\setlength{\tabcolsep}{4pt}
\caption{Yield strength under source-grouped five-fold cross-validation. MAE and RMSE in MPa; MAPE in \%.}
\label{tab:si_predictor_ys}
\begin{tabular}{lcccc}
\toprule
Model & MAE & RMSE & MAPE & $R^2$ \\
\midrule
\multicolumn{5}{l}{\textit{Baseline regressors, same inputs}} \\
XGBoost & 196.2$\pm$39.3 & 266.5$\pm$33.2 & 16.2$\pm$3.2 & 0.43$\pm$0.33 \\
LightGBM & 194.5$\pm$44.9 & 273.0$\pm$42.3 & 15.7$\pm$2.8 & 0.40$\pm$0.44 \\
CatBoost & 205.9$\pm$41.4 & 275.1$\pm$55.2 & 16.2$\pm$3.0 & 0.39$\pm$0.46 \\
Ridge & 262.8$\pm$53.3 & 348.5$\pm$77.5 & 21.6$\pm$6.2 & 0.02$\pm$1.00 \\
RF & 194.0$\pm$70.6 & 268.5$\pm$72.7 & 16.3$\pm$7.6 & 0.42$\pm$0.34 \\
\multicolumn{5}{l}{\textit{Published models, composition only}} \\
MODNet & 229.7$\pm$76.0 & 327.0$\pm$109.2 & 20.7$\pm$9.0 & 0.14$\pm$0.88 \\
CrabNet & 244.9$\pm$34.1 & 316.8$\pm$55.5 & 20.4$\pm$4.3 & 0.19$\pm$0.27 \\
\multicolumn{5}{l}{\textit{Ours}} \\
Comp only & 187.9$\pm$56.9 & 263.1$\pm$65.1 & 15.9$\pm$5.9 & 0.44$\pm$0.43 \\
Proc only & 253.2$\pm$43.1 & 323.9$\pm$42.5 & 19.9$\pm$4.1 & 0.15$\pm$0.45 \\
Proc + Text & 222.5$\pm$61.7 & 284.3$\pm$62.1 & 17.7$\pm$3.7 & 0.35$\pm$0.46 \\
Comp + Proc & 214.0$\pm$43.1 & 280.9$\pm$60.4 & 17.1$\pm$4.7 & 0.36$\pm$0.44 \\
Full, pretrain only & 419.0$\pm$156.6 & 516.7$\pm$160.8 & 27.4$\pm$7.8 & $-$1.15$\pm$2.49 \\
Full, fine-tune only, no patent data & 241.6$\pm$86.9 & 334.3$\pm$111.7 & 21.0$\pm$9.8 & 0.10$\pm$1.16 \\
Full, fine-tune only, bulk-fitted encoder & 189.4$\pm$49.3 & 253.9$\pm$62.2 & 15.5$\pm$5.3 & 0.48$\pm$0.23 \\
\textbf{Full, pretrain + fine-tune} & \textbf{182.4$\pm$24.8} & \textbf{244.1$\pm$34.0} & \textbf{14.9$\pm$1.7} & \textbf{0.52$\pm$0.21} \\
\bottomrule
\end{tabular}
\end{table}

\begin{table}[H]
\centering
\small
\setlength{\tabcolsep}{4pt}
\caption{Ultimate tensile strength under source-grouped five-fold cross-validation. MAE and RMSE in MPa; MAPE in \%.}
\label{tab:si_predictor_uts}
\begin{tabular}{lcccc}
\toprule
Model & MAE & RMSE & MAPE & $R^2$ \\
\midrule
\multicolumn{5}{l}{\textit{Baseline regressors, same inputs}} \\
XGBoost & 224.5$\pm$71.6 & 297.0$\pm$92.0 & 14.8$\pm$6.6 & 0.43$\pm$0.38 \\
LightGBM & 243.1$\pm$65.2 & 311.6$\pm$81.4 & 15.9$\pm$7.0 & 0.37$\pm$0.36 \\
CatBoost & 204.6$\pm$66.8 & 270.3$\pm$76.5 & 12.7$\pm$3.6 & 0.53$\pm$0.46 \\
Ridge & 311.9$\pm$71.3 & 393.4$\pm$52.6 & 20.6$\pm$6.9 & $-$0.00$\pm$0.83 \\
RF & 201.9$\pm$49.9 & 265.4$\pm$65.8 & 13.4$\pm$4.7 & 0.54$\pm$0.34 \\
\multicolumn{5}{l}{\textit{Published models, composition only}} \\
MODNet & 203.5$\pm$57.7 & 292.9$\pm$89.4 & 13.7$\pm$5.8 & 0.44$\pm$0.41 \\
CrabNet & 237.8$\pm$33.5 & 305.2$\pm$37.8 & 16.2$\pm$3.5 & 0.40$\pm$0.25 \\
\multicolumn{5}{l}{\textit{Ours}} \\
Comp only & 191.1$\pm$31.6 & 253.0$\pm$41.1 & 12.8$\pm$3.6 & 0.58$\pm$0.36 \\
Proc only & 262.3$\pm$42.2 & 324.9$\pm$46.0 & 16.3$\pm$2.3 & 0.31$\pm$0.35 \\
Proc + Text & 244.6$\pm$62.1 & 308.4$\pm$73.1 & 15.6$\pm$4.0 & 0.38$\pm$0.26 \\
Comp + Proc & 188.6$\pm$32.0 & 238.6$\pm$28.1 & 11.8$\pm$1.5 & 0.63$\pm$0.26 \\
Full, pretrain only & 408.4$\pm$178.2 & 506.0$\pm$190.8 & 22.8$\pm$8.3 & $-$0.66$\pm$2.12 \\
Full, fine-tune only, no patent data & 279.4$\pm$76.9 & 424.0$\pm$154.6 & 20.0$\pm$8.7 & $-$0.17$\pm$0.91 \\
Full, fine-tune only, bulk-fitted encoder & 191.1$\pm$34.3 & 249.6$\pm$40.8 & 12.3$\pm$3.0 & 0.60$\pm$0.18 \\
\textbf{Full, pretrain + fine-tune} & \textbf{181.2$\pm$37.9} & \textbf{238.8$\pm$36.6} & \textbf{11.3$\pm$1.8} & \textbf{0.63$\pm$0.15} \\
\bottomrule
\end{tabular}
\end{table}

\begin{table}[H]
\centering
\small
\setlength{\tabcolsep}{4pt}
\caption{Total elongation under source-grouped five-fold cross-validation. MAE and RMSE in percentage points; MAPE in \%.}
\label{tab:si_predictor_el}
\begin{tabular}{lcccc}
\toprule
Model & MAE & RMSE & MAPE & $R^2$ \\
\midrule
\multicolumn{5}{l}{\textit{Baseline regressors, same inputs}} \\
XGBoost & 3.25$\pm$0.94 & 4.27$\pm$1.28 & 32.5$\pm$14.7 & $-$0.01$\pm$0.18 \\
LightGBM & 3.25$\pm$0.74 & 4.32$\pm$1.13 & 32.2$\pm$11.2 & $-$0.03$\pm$0.24 \\
CatBoost & 3.30$\pm$0.72 & 4.38$\pm$1.03 & 34.3$\pm$12.6 & $-$0.06$\pm$0.20 \\
Ridge & 4.11$\pm$1.07 & 5.50$\pm$1.37 & 41.4$\pm$13.7 & $-$0.68$\pm$1.32 \\
RF & 3.22$\pm$0.89 & 4.31$\pm$1.16 & 32.2$\pm$12.4 & $-$0.03$\pm$0.20 \\
\multicolumn{5}{l}{\textit{Published models, composition only}} \\
MODNet & 3.30$\pm$0.82 & 4.22$\pm$0.94 & 30.2$\pm$10.3 & 0.00$\pm$0.27 \\
CrabNet & 3.36$\pm$0.71 & 4.40$\pm$0.75 & 32.7$\pm$10.3 & $-$0.08$\pm$0.38 \\
\multicolumn{5}{l}{\textit{Ours}} \\
Comp only & 3.02$\pm$0.85 & 4.19$\pm$1.13 & 31.3$\pm$13.4 & 0.03$\pm$0.31 \\
Proc only & 2.94$\pm$0.94 & 4.00$\pm$1.23 & 30.2$\pm$12.6 & 0.12$\pm$0.23 \\
Proc + Text & 3.03$\pm$0.58 & 3.99$\pm$0.81 & 30.6$\pm$9.2 & 0.12$\pm$0.20 \\
Comp + Proc & 2.67$\pm$0.83 & 3.63$\pm$1.08 & 28.3$\pm$12.2 & 0.27$\pm$0.26 \\
Full, pretrain only & 4.36$\pm$1.70 & 5.57$\pm$1.71 & 45.7$\pm$16.1 & $-$0.72$\pm$2.28 \\
Full, fine-tune only, no patent data & 3.17$\pm$0.49 & 3.98$\pm$0.58 & 30.1$\pm$7.3 & 0.13$\pm$0.55 \\
Full, fine-tune only, bulk-fitted encoder & 2.92$\pm$0.81 & 3.92$\pm$1.16 & 30.6$\pm$12.6 & 0.15$\pm$0.21 \\
\textbf{Full, pretrain + fine-tune} & \textbf{2.75$\pm$0.61} & \textbf{3.74$\pm$0.80} & \textbf{29.1$\pm$10.6} & \textbf{0.21$\pm$0.18} \\
\bottomrule
\end{tabular}
\end{table}
\begin{table}[H]
\centering
\footnotesize
\setlength{\tabcolsep}{3pt}
\renewcommand{\arraystretch}{1}
\caption{Predictor metrics under random (row-level) five-fold cross-validation,
split seed 1. Rows from one source fall in both training and test folds, so these
errors are a leakage ceiling rather than an estimate of error on unseen alloys;
compare Tables~\ref{tab:si_predictor_ys}--\ref{tab:si_predictor_el}. Pooled over
held-out rows $\pm$ s.d.\ over folds; MAE and RMSE in MPa (YS, UTS) and percentage
points (El); MAPE in \%. MODNet and CrabNet were evaluated on the source-grouped
split only.}
\label{tab:si_predictor_random}
\begin{adjustbox}{max width=\linewidth}
\begin{tabular}{l cccc cccc cccc}
\toprule
 & \multicolumn{4}{c}{Yield strength} & \multicolumn{4}{c}{Tensile strength} & \multicolumn{4}{c}{Total elongation} \\
\cmidrule(lr){2-5}\cmidrule(lr){6-9}\cmidrule(lr){10-13}
Model & MAE & RMSE & MAPE & $R^2$ & MAE & RMSE & MAPE & $R^2$ & MAE & RMSE & MAPE & $R^2$ \\
\midrule
\multicolumn{13}{l}{\textit{Baseline regressors, same inputs}} \\
XGBoost & 75.9$\pm$11.1 & 138.7$\pm$51.8 & 5.8$\pm$1.3 & 0.85$\pm$0.09 & 73.3$\pm$10.6 & 136.7$\pm$53.4 & 4.4$\pm$0.5 & 0.88$\pm$0.09 & 1.40$\pm$0.16 & 2.18$\pm$0.15 & 13.7$\pm$3.6 & 0.74$\pm$0.08 \\
LightGBM & 77.3$\pm$8.4 & 135.1$\pm$48.2 & 5.9$\pm$1.3 & 0.85$\pm$0.08 & 81.3$\pm$9.1 & 142.8$\pm$48.9 & 4.9$\pm$0.4 & 0.87$\pm$0.08 & 1.49$\pm$0.11 & 2.30$\pm$0.12 & 14.7$\pm$4.3 & 0.71$\pm$0.06 \\
CatBoost & 78.9$\pm$11.3 & 143.3$\pm$55.8 & 5.9$\pm$1.2 & 0.83$\pm$0.10 & 74.8$\pm$9.1 & 141.4$\pm$58.5 & 4.4$\pm$0.3 & 0.87$\pm$0.10 & 1.42$\pm$0.13 & 2.17$\pm$0.09 & 14.0$\pm$3.5 & 0.74$\pm$0.08 \\
Ridge & 104.1$\pm$9.2 & 156.1$\pm$26.5 & 8.3$\pm$1.4 & 0.80$\pm$0.04 & 87.4$\pm$5.5 & 127.4$\pm$14.8 & 5.5$\pm$0.6 & 0.89$\pm$0.02 & 1.73$\pm$0.32 & 2.79$\pm$0.52 & 17.5$\pm$5.4 & 0.57$\pm$0.10 \\
RF & 79.8$\pm$17.6 & 139.5$\pm$55.6 & 6.3$\pm$2.1 & 0.84$\pm$0.10 & 86.9$\pm$12.6 & 148.9$\pm$49.8 & 5.3$\pm$0.5 & 0.86$\pm$0.09 & 1.64$\pm$0.19 & 2.62$\pm$0.32 & 17.4$\pm$6.0 & 0.62$\pm$0.06 \\
\multicolumn{13}{l}{\textit{Ours}} \\
Comp only & 109.0$\pm$28.0 & 173.1$\pm$56.5 & 9.0$\pm$3.2 & 0.76$\pm$0.11 & 113.1$\pm$12.4 & 168.9$\pm$31.4 & 7.1$\pm$0.9 & 0.81$\pm$0.05 & 1.77$\pm$0.26 & 2.71$\pm$0.37 & 18.0$\pm$5.4 & 0.59$\pm$0.11 \\
Proc only & 88.9$\pm$14.5 & 155.2$\pm$51.2 & 7.0$\pm$1.9 & 0.81$\pm$0.09 & 98.8$\pm$10.2 & 161.8$\pm$34.9 & 6.0$\pm$0.9 & 0.83$\pm$0.06 & 1.55$\pm$0.34 & 2.67$\pm$0.73 & 16.8$\pm$6.3 & 0.61$\pm$0.14 \\
Proc + Text & 89.5$\pm$14.3 & 157.2$\pm$56.0 & 6.9$\pm$1.7 & 0.80$\pm$0.11 & 97.2$\pm$7.6 & 161.1$\pm$37.3 & 5.9$\pm$0.7 & 0.83$\pm$0.07 & 1.55$\pm$0.31 & 2.65$\pm$0.57 & 16.7$\pm$5.9 & 0.61$\pm$0.10 \\
Comp + Proc & 73.4$\pm$13.8 & 133.5$\pm$64.0 & 5.7$\pm$1.9 & 0.86$\pm$0.11 & 81.5$\pm$4.7 & 135.0$\pm$39.4 & 4.9$\pm$0.3 & 0.88$\pm$0.06 & 1.49$\pm$0.31 & 2.46$\pm$0.61 & 16.0$\pm$5.9 & 0.67$\pm$0.12 \\
Pretrain only & 432.3$\pm$31.5 & 522.1$\pm$39.8 & 28.6$\pm$2.0 & $-$1.20$\pm$0.40 & 419.8$\pm$47.8 & 514.7$\pm$55.0 & 23.6$\pm$1.9 & $-$0.72$\pm$0.27 & 4.44$\pm$0.43 & 5.74$\pm$0.39 & 46.9$\pm$8.6 & $-$0.82$\pm$0.33 \\
FT only, no patent & 73.4$\pm$15.8 & 132.4$\pm$57.8 & 6.0$\pm$2.0 & 0.86$\pm$0.09 & 77.7$\pm$8.7 & 130.2$\pm$35.3 & 4.8$\pm$0.7 & 0.89$\pm$0.05 & 1.46$\pm$0.30 & 2.57$\pm$0.67 & 15.8$\pm$5.7 & 0.63$\pm$0.13 \\
FT only, bulk enc. & 74.4$\pm$13.5 & 133.5$\pm$54.6 & 5.7$\pm$1.7 & 0.86$\pm$0.09 & 84.2$\pm$7.2 & 138.6$\pm$35.5 & 5.1$\pm$0.7 & 0.88$\pm$0.05 & 1.49$\pm$0.31 & 2.62$\pm$0.62 & 16.2$\pm$5.7 & 0.62$\pm$0.12 \\
\textbf{Deployed} & \textbf{71.6$\pm$13.8} & \textbf{129.9$\pm$59.5} & \textbf{5.6$\pm$1.7} & \textbf{0.86$\pm$0.10} & \textbf{77.1$\pm$7.9} & \textbf{132.4$\pm$43.0} & \textbf{4.7$\pm$0.6} & \textbf{0.89$\pm$0.07} & \textbf{1.48$\pm$0.28} & \textbf{2.52$\pm$0.54} & \textbf{16.0$\pm$5.6} & \textbf{0.65$\pm$0.10} \\
\bottomrule
\end{tabular}
\end{adjustbox}
\end{table}

\section{Validator}
\label{si:validator}

The validator checks both the LLM's proposed search regions and each candidate the optimizer generates. 

\paragraph{Search bounds.} Every candidate must satisfy three composition rules before it is scored. (i) No element is negative and the Fe balance is at least 60\,wt\%. (ii) Each element lies inside a corpus envelope: the 0.1--99.9th
percentile range of the corpus, widened to twice its width about its center (floored at 0) and extended where needed to include the anchor. (iii) Each element satisfies any user bound; user bounds are never widened nor changed. An LLM-proposed region that does not contain the anchor is rejected, and the LLM is asked once to revise it.

\paragraph{Route rules.} A processing route is rejected if
\begin{itemize}
    \item it has fewer than 1 or more than 25 steps
    \item its austenitizing, quenching, and tempering (or aging) steps are out of that order
    \item a tempering or aging temperature is not below the austenitizing temperature, or an aging temperature is at or below room temperature
    \item any duration is not positive, or any rate lies outside the corpus range (0.0056--1000\,\textdegree C\,s$^{-1}$)
\end{itemize}
We furthermore check if the austenitizing temperature lies outside $[T_{\mathrm{lo}}, T_{\mathrm{hi}}]$, with $T_{\mathrm{hi}} =
1250$\,\textdegree C and $T_{\mathrm{lo}} = 816$\,\textdegree C by default (both are the 1st and 99th percentile of the austenitizing temperatures in the corpus). For low-alloy candidates (Ni $\leq$ 4, Ti $\leq$ 0.1, Cr $\leq$ 5, Mo $\leq$ 2, Al $\leq$ 0.5, and total alloying content $\leq$ 10\,wt\%) whose route states an austenitizing temperature, $T_{\mathrm{lo}}$ is raised to an estimate of $\mathrm{Ac}_3$, the temperature above which the steel is fully austenitic. We use the empirical extended formula of Andrews:
\begin{equation}
\begin{aligned}
\mathrm{Ac}_3\,(^\circ\mathrm{C}) ={}& 910 - 203\sqrt{\mathrm{C}}
  - 15.2\,\mathrm{Ni} + 44.7\,\mathrm{Si} + 104\,\mathrm{V}
  + 31.5\,\mathrm{Mo} + 13.1\,\mathrm{W} \\
  & - 30\,\mathrm{Mn} - 11\,\mathrm{Cr} - 20\,\mathrm{Cu}
  + 700\,\mathrm{P} + 400\,\mathrm{Al} + 120\,\mathrm{As}
  + 400\,\mathrm{Ti},
\end{aligned}
\label{eq:si_ac3}
\end{equation} 
We note that the low alloy limits and the $\mathrm{Ac}_3$ estimate are approximate heuristics that can be replaced with other measures.

\section{Optimization Settings and Generator Results}
\label{si:optgen}

\subsection{Optimization Algorithms}
\label{si:opt}
We compare the three strategies (random sampling, NSGA-II, and multi-objective Bayesian optimization). All three use the same predictor, validation rules, and evaluation budget. The search varies nine composition variables (C, Mn, Si, Cr, Ni, Co, Mo, Al, and Ti), while the processing route is fixed to the anchor alloy. Table~\ref{tab:si_opt_settings} summarizes the optimizer configurations.
\begin{table}[H]
\centering
\small
\caption{Optimizer configurations used in the search-space comparison.
All methods are evaluated over five independent runs with seeds 0--4.}
\label{tab:si_opt_settings}
\begin{tabular}{p{0.21\linewidth}p{0.23\linewidth}p{0.23\linewidth}p{0.23\linewidth}}
\toprule
Setting & Random & NSGA-II & Bayesian optimization \\
\midrule
Scored-candidate budget
& 505
& 505
& 505 \\
Initialization
& Anchor and uniform random samples
& Anchor and uniform random samples
& Anchor and uniform random samples \\
Batch size
& 20 uniform samples
& 20 offspring
& 20 jointly selected candidates \\
Population
& --
& 40 (LLM/shuffled); 44 (local)
& -- \\
Selection
& --
& Binary tournament using rank and crowding distance
& -- \\
Crossover
& --
& SBX, $\eta_c=15$, $p_c=0.9$
& -- \\
Mutation
& --
& Polynomial, $\eta_m=20$, $p_m=1/d$
& -- \\
Surrogate
& --
& --
& Independent SingleTaskGP for each output \\
Acquisition
& --
& --
& qLogNEHVI \\
Independent runs
& 5
& 5
& 5 \\
\bottomrule
\end{tabular}
\end{table}

Each run has a budget of 505 scored candidates, including anchor evaluation. For the LLM-proposed and shuffled search spaces,
five regions are optimized independently, each with 101 evaluations (one anchor evaluation, 40 initial samples, and three batches of 20). The local search uses a single region with 44 initial samples, 23 batches of 20, and 1 anchor evaluation. Specifically, initial candidates are drawn uniformly from specified bounds and retained only if they pass screening. As stated, the domain support score is screened with $d(x)\leq 1.5$ before evaluation. Rejected proposals
do not consume the evaluation budget. Rejection sampling allows up to
$\max(20n,2000)$ attempts per draw (for NSGA-II, up to $20q$ breeding attempts). Additional implementation settings are summarized in
Table~\ref{tab:si_opt_settings}.

For the lower bound used in optimization, we set $\kappa=1$. The elongation requirement is defined as at least 80\% of the anchor's lower predictive bound. NSGA-II handles this constraint through Deb's constrained domination, while Bayesian optimization models the constraint violation as an additional GP output and incorporates it into acquisition. Random sampling evaluates uniformly sampled feasible designs.

\subsection{Generator Results}
\label{si:gen_results}

From the main text's figure, we specify the details of the optimization strategy analysis, looking at AF-1410 and additionally PH 13-8 Mo (H950 condition). 
Tables~\ref{tab:si_hv} and~\ref{tab:si_gate} give the full results of the search-space comparison in Figure~\ref{fig:fig_optimizer} of the main text for AF-1410 and, additionally, for PH 13-8 Mo (H950).

\begin{table}[H]
\centering
\footnotesize
\setlength{\tabcolsep}{4pt}
\caption{Hypervolume of the feasible front by search space and optimizer,
mean $\pm$ s.d.\ over five seeds, with reference point
$(r_{\mathrm{YS}}, r_{\mathrm{UTS}}, r_{\mathrm{cost}}) = (0.8, 0.8, 1.0)$.
Ratios are computed from unrounded means. Bold marks the highest mean in each
row}
\label{tab:si_hv}
\begin{adjustbox}{max width=\linewidth}
\begin{tabular}{llccccc}
\toprule
 & & \multicolumn{3}{c}{Hypervolume} & \multicolumn{2}{c}{Ratio} \\
\cmidrule(lr){3-5}\cmidrule(lr){6-7}
Anchor & Optimizer & Local & Shuffled & LLM & LLM/Local & LLM/Shuffled \\
\midrule
\multirow{3}{*}{AF-1410}
 & Random  & $0.0464\pm0.0024$ & $0.0084\pm0.0093$ & {\boldmath$0.0715\pm0.0018$} & 1.54 & 8.49 \\
 & NSGA-II & $0.0468\pm0.0045$ & $0.0086\pm0.0094$ & {\boldmath$0.0729\pm0.0023$} & 1.56 & 8.45 \\
 & BO      & $0.0612\pm0.0008$ & $0.0090\pm0.0093$ & {\boldmath$0.0814\pm0.0004$} & 1.33 & 9.04 \\
\midrule
\multirow{3}{*}{PH 13-8 Mo}
 & Random  & $0.0116\pm0.0019$ & $0.0085\pm0.0034$ & {\boldmath$0.0187\pm0.0006$} & 1.60 & 2.19 \\
 & NSGA-II & $0.0123\pm0.0042$ & $0.0088\pm0.0037$ & {\boldmath$0.0184\pm0.0007$} & 1.50 & 2.08 \\
 & BO      & $0.0218\pm0.0010$ & $0.0110\pm0.0040$ & {\boldmath$0.0222\pm0.0003$} & 1.02 & 2.01 \\
\bottomrule
\end{tabular}
\end{adjustbox}
\end{table}

\begin{table}[H]
\centering
\small
\caption{Fraction of proposals rejected by the support gate
($d(\mathbf{x}) > 1.5$), mean over five seeds. Bold marks the lowest
rejection in each row. BO$^{*}$ fractions include its random acquisition-pool
proposals and are not directly comparable with random sampling and NSGA-II.}
\label{tab:si_gate}
\begin{tabular}{llccc}
\toprule
Anchor & Optimizer & Local & Shuffled & LLM \\
\midrule
\multirow{3}{*}{AF-1410}
 & Random   & 63.6\% & 23.5\% & \textbf{14.6\%} \\
 & NSGA-II  & 20.4\% & 13.0\% & \textbf{7.1\%} \\
 & BO$^{*}$ & 63.6\% & 22.4\% & \textbf{13.5\%} \\
\midrule
\multirow{3}{*}{PH 13-8 Mo}
 & Random   & 69.8\% & \textbf{43.1\%} & 61.6\% \\
 & NSGA-II  & \textbf{22.2\%} & 29.8\% & 42.6\% \\
 & BO$^{*}$ & 69.5\% & \textbf{42.5\%} & 63.5\% \\
\bottomrule
\end{tabular}
\end{table}

\section{Agent Specifications}
\label{si:agent}

\subsection{Configurations}
\label{si:config}

The agent uses a client LLM to coordinate the redesign workflow through two MCP servers, which are the predictor server and the generator server. The client LLM is solely used to call numerical tools and propose search regions and processing windows. The client LLM that we used was Claude Opus 5.5 with medium reasoning effort (used in Claude Code and Claude Desktop). The available tools and functions are summarized in Table~\ref{tab:si_agent_tools}. 

\begin{table}[H]
\centering
\small
\caption{All tools exposed by the predictor and generator MCP servers.}
\label{tab:si_agent_tools}
\begin{tabular}{>{\raggedright\arraybackslash}p{0.27\linewidth}>{\raggedright\arraybackslash}p{0.65\linewidth}}
\toprule
Tool & Function \\
\midrule
\multicolumn{2}{l}{\textit{Predictor server}} \\
\texttt{predict} & Predicts YS, UTS, and elongation with ensemble uncertainty
  for one or more candidates. \\
\texttt{predict\_corpus\_row} & Predicts a corpus record and returns its
  reported properties and prediction errors. \\
\texttt{check\_design} & Checks a design against the validator rules and
  reports admissibility and advisory notes. \\
\texttt{alloy\_cost} & Computes raw-material cost and per-element
  contributions. \\
\texttt{model\_info} & Returns model details, performance metrics, and
  prediction caveats. \\
\midrule
\multicolumn{2}{l}{\textit{Generator server}} \\
\texttt{design\_settings} & Returns the available session settings. \\
\texttt{start\_design} & Opens a session, evaluates the anchor, and returns
  the composition-region prompt. \\
\texttt{search\_composition} & Searches the proposed composition regions
  with the processing route fixed. \\
\texttt{search\_process} & Searches processing parameters for the selected
  compositions with chemistry fixed. \\
\texttt{design\_front} & Returns the constrained Pareto front and candidate
  records. \\
\texttt{list\_sessions} & Lists active sessions and their progress. \\
\bottomrule
\end{tabular}
\end{table}

\subsection{Prompt Details}
\label{si:agent_prompt}
The general prompt skeleton is shown in Prompt~\ref{lst:general_prompt}. Then, as the generator is composed of two task-specific prompting stages, the prompt that is called internally is different. First, the composition-region request provides the anchor composition, processing description, predicted properties, and other necessary information. The client LLM responds with a set of named search regions. The specific prompt is shown in Prompt~\ref{lst:composition_prompt}. Then, the processing-route request supplies the selected composition and anchor's processing information. In the same manner as the previous stage, the LLM is supplied with necessary information and proposes the bounds. The specific prompt is shown in Prompt~\ref{lst:process_prompt}. Both of the stages require structured JSON outputs.  

\begin{lstlisting}[
    style=prompt,
    caption={Prompt Skeleton},
    label={lst:general_prompt}]
Use the steel-predictor and steel-generator tools to redesign the baseline below. Treat the supplied alloy only as Baseline A. Reason from its composition, process, predictor outputs, raw-material costs and general metallurgy. Do not retrieve or reproduce a named commercial grade, patent alloy or literature composition.

BASELINE A: <alloy name>
  composition, wt\%: <element value, ...>, Fe balance
  process: "<step 1>; <step 2>; ..."
  reported: YS <> MPa, UTS <> MPa, elongation <> %

SETTINGS (pass exactly)
  start_design: anchor = "<alloy name>", kappa = <value>, n_iter = <n>,
  n_picks = <k>, seed = <s>, user_bounds = {<element>: [<min>, <max>], ...}
  <Reason for each user bound, e.g., unavailable elements pinned to 0.>

COMPOSITION REGIONS
* Each region must contain Baseline A's value for every element it names (low <= baseline <= high); to explore reducing an element, write [0, baseline] or wider. Elements a region does not name stay at baseline.
* <Other User Enforced Rules>
* One region per metallurgical mechanism, each with a one-sentence
  rationale. A box permitting two mechanisms permits an alloy that is
  neither.
* Stay within the alloy class: <class>. Only <allowed elements> may be
  added or varied. <Optional guiding questions.>

PROCESS ROUTES
* Keep the step list: <step 1> -> <step 2> -> ...
* Propose windows on temperature only; no "*.duration" keys.
  <Other route restrictions, e.g., keep the quench medium.>

RUN PROTOCOL
1. start_design with the settings above. Answer the region prompt and save the regions to regions/<anchor>.json before searching.
2. search_composition. If a region is rejected, revise it once and save the accepted set.
3. Answer the route prompt, save the routes to routes/<anchor>.json, then
   search_process.
4. design_front(out_path="final/<anchor>/<run>.json").
<Additional runs reuse the saved regions and routes without re-answering
the prompts: further seeds, explorative configuration, diagnostics,
sensitivity sweeps.>

SELECTION
* Pool the safe runs and drop duplicates. Rank by score_weighted and pick <N> distinct candidates (<distinctness rule>).
* Elongation passing its floor is not evidence of retained ductility.
  <Unmodelled properties, e.g., toughness or hardenability: flag any
  candidate likely to reduce them.>

OUTPUT
1. The front as a table <and requested plots>.
2. For each candidate: composition and change from Baseline A; route steps and exact process_text; predicted YS, UTS and elongation with CV+ interval [L, U] and ensemble_sd; d_support; cost and cost change; at_bound entries; advisory notes.
3. One paragraph per candidate on the strengthening mechanism.
4. Baseline predictions: (a) reported; (b) Baseline A chemistry, real
   process text; (c) Baseline A chemistry, template process text
   <; (d) chemistry with unavailable elements removed>. Composition-stage retentions divide by (b), process-stage retentions by (c).
\end{lstlisting}

\begin{lstlisting}[
    style=prompt,
    caption={Composition Prompt},
    label={lst:composition_prompt}]
You choose where to look for a CHEAPER version of a steel.

You do not propose compositions. You propose regions -- which elements should
move and over what range -- and a numerical optimiser searches inside them.

Goal: cut raw-material cost while keeping as much UTS and yield strength as
possible. Elongation must not fall below its floor. Losing some strength to
save real money is the trade being made; the optimiser maps the curve.

Rules
- One region per strategy. If two changes are alternatives, they are two
  regions, not one wide box: a box permitting both permits an alloy that is
  neither.
- Give a mechanism, not a wish: name the element that moves and the effect
  it is expected to have, so the claim is checkable. "Cheaper" is not.
- Every region must CONTAIN the current composition. For each element you
  name, low <= current value <= high. A box that sits wholly on one side of
  the current value is rejected: the optimiser just runs to its edge.
- Removal is written as [0, current]: "X": [0.0, 4.0] on a steel with
  4.0 wt% of element X. The optimiser then maps the whole way from here to
  zero. Never pin an element to zero.
- An element the steel does not contain can be added as [0, x]. A range
  that starts above zero, like [0.5, 1.0], excludes the current 0 and is
  rejected.
- [v, v] holds an element fixed and is allowed only at its current value.
- Elements you do not list stay at the current value -- except those in
  "fixed_by_user", which are held at the user's value in every region
  whatever you write. Do not name them.
- "user_bounds" are hard floors and ceilings, [lo, hi] with null for an open
  side, that every candidate must satisfy. Your box is cut to them before the
  search, so a box mostly outside them wastes the region. A box must still
  contain the current value; if the current value breaks a bound, name that
  element so the search can move it back inside.

Return one JSON object and nothing else. Keys of "bounds" are element
symbols. The shape, for a steel with 4.0 X and 0.5 Z (X and Z stand for any
two elements; the numbers are placeholders, not advice):
{"regions": [{"name": "<short name>", "rationale": "<mechanism>",
              "bounds": {"X": [0.0, 4.0], "Z": [0.5, 1.5]}}]}
\end{lstlisting}

\begin{lstlisting}[
    style=prompt,
    caption={Process Prompt},
    label={lst:process_prompt}]
You choose processing routes for a fixed steel composition.

The composition cannot change, so raw-material cost is fixed. The job is to
recover as much strength as possible through processing alone.

Rules
- Each route is a distinct strategy, in chronological order.
- Give each numeric condition a window, not a value -- the optimiser searches
  the window. Windows must be mutually satisfiable: a temper cannot sit above
  its austenitising window.
- The template's slots are "{step.field}", numbered from zero, so a route with
  two tempers has two distinguishable temperatures.
- Keep to conditions a real mill could run.
- Operations: heating, holding, rolling, forging, cooling, quenching,
  annealing, austenitizing, tempering, aging, normalizing, homogenizing.
  Media: air, water, oil, furnace, salt, gas.

Return one JSON object and nothing else. The shape (operations, media and
<lo>/<hi> are placeholders, not advice; temperatures in C, durations in s):
{"routes": [{"name": "<short name>",
             "rationale": "<mechanism>",
             "steps": [{"operation": "<operation>"},
                       {"operation": "<operation>", "medium": "<medium>"},
                       {"operation": "<operation>"}],
             "bounds": {"0.temperature": [<lo>, <hi>], "0.duration": [<lo>, <hi>],
                        "2.temperature": [<lo>, <hi>]},
             "template": "<verb> at {0.temperature} for {0.duration}; <verb>
                          in <medium>; <verb> at {2.temperature}."}]}
\end{lstlisting}

\subsection{Redesign Cases}
\label{si:agent_cases}

Table~\ref{tab:si_agent_cases} summarizes the anchor-specific constraints and the composition regions and processing routes proposed by the LLM for the four chosen alloys that we used for experimental validation. 

\begin{table}[H]
\centering
\footnotesize
\setlength{\tabcolsep}{4pt}
\caption{Constraints and LLM-proposed search regions for the experimental
redesign cases. Composition bounds are in wt\%; routes vary temperatures (\textdegree C) and duration are varied along the processing routes. The region and route that produced the cast design are
marked $\star$. Elements a region does not name stay at the anchor value.
For USAF-96 and AerMet 100, the region bounds and
route windows were not retained; the values of the selected route are given
instead.}
\label{tab:si_agent_cases}
\begin{tabularx}{\linewidth}{>{\raggedright\arraybackslash}p{0.11\linewidth}
  >{\raggedright\arraybackslash}X
  >{\raggedright\arraybackslash}X
  >{\raggedright\arraybackslash}X}
\toprule
Anchor & User constraints & Composition regions & Processing routes \\
\midrule
USAF-96
& V, Cu $= 0$; P, S, N at baseline; C $\le 0.32$, Ni $\le 5.0$,
  Co $\le 5.0$; Cr 2.0--3.0, Si 0.7--1.5, Mn 0.4--1.0; no B; every region
  names C, Mo, Ni and Co; water quench kept. The prompt listed three example
  mechanisms.
& (1)$\star$ Cr-rich carbide tempering resistance at reduced Mo;
  (2) higher-C + Si temper-retarded lath martensite;
  (3) Ti/Al-assisted precipitation (no point reached the final front).
  All 16 front points came from region~(2).
& Fine-grain route; high-solution route$\star$. Selected: austenitize
  1078 (anchor 1010) for 45\,min, water quench to 52, temper 201 (anchor 204)
  for 3\,h. \\
\midrule
Eglin
& W, V, Cu, Ca $= 0$; C $\le 0.30$; P, S, N, Al not varied; stay a
  low-alloy, medium-carbon quench-and-low-temper martensitic steel; step list
  and oil quench kept. The prompt suggested replacing W and V with, e.g., Mo,
  Cr, Si or Mn.
& (1) Mo-for-W carbide substitution: Mo 0.36--1.50;
  (2) Si-led temper resistance: Si 0.80--2.00;
  (3) cheap matrix C and Mn: C 0.20--0.30, Mn 0.30--1.60;
  (4)$\star$ Cr-for-Ni substitution: Cr 2.00--4.00, Ni 0--1.03;
  (5) Ti microalloying for V: Ti 0--0.10
& Normalize / austenitize / temper:
  (1) reference low-temper window, 920--985 / 900--950 / 200--300;
  (2)$\star$ high austenitize to dissolve alloy carbides, 950--1030 /
  950--1035 / 180--280;
  (3) fine-grain low austenitize, minimum temper, 890--955 / 870--925 /
  150--235 \\
\midrule
PH 13-8 Mo
& Ni $\ge 5.0$, C $\le 0.30$; P, S, N not varied; stay a low-carbon
  martensitic PH stainless steel strengthened by Ni--Al or Ni--Ti
  precipitates; step list kept, cooling below 16\,\textdegree C kept.
& Five regions, one mechanism each, Co excluded:
  (1)$\star$ Mo reduction: Mo 0--2.25;
  (2) Mn substitutes Ni: Ni 5.0--8.0, Mn 0.10--1.50;
  (3) NiAl compensation: Mo 0--2.25, Al 1.125--1.60;
  (4) $\eta$-Ni$_3$Ti compensation: Mo 0--2.25, Ti 0--0.50;
  (5) Cr--Ni phase balance: Cr 11.50--12.75, Ni 5.0--8.0
& Solution / age:
  (1) baseline solution, age only, 927 (fixed) / 482--566;
  (2) hotter solution for full dissolution, 927--1010 / 482--540;
  (3)$\star$ cooler solution for grain refinement, 871--927 / 482--540.
  Selected: 918 / 482. \\
\midrule
AerMet 100
& C $\le 0.35$, Co $\le 5.0$, Ni $\le 6.0$, Mo $\le 2.0$; every region
  names C, Ni and Co; stay a Ni--Co secondary-hardening martensitic steel;
  oil quench and $-73$\,\textdegree C hold kept. The prompt listed three
  example mechanisms.
& (1) Cr/Mo M$_2$C secondary hardening at reduced Co;
  (2)$\star$ higher-C lath martensite with Si temper retardation;
  (3) Ni--Al/Ti inter-metallic precipitation, rejected entirely by the support
  gate. All 9 front points came from region~(2).
& Includes a double-age route$\star$ that adds an aging step. Selected:
  solution treat 906 (anchor 885) for 1\,h, oil quench, $-73$ hold 1\,h,
  age 450 for 4\,h then 470 for 4\,h (anchor: single age 482 for 6\,h). \\
\bottomrule
\end{tabularx}
\end{table}

\subsection{Computational Usage}
\label{si:agent_usage}

Table~\ref{tab:si_tokens} reports the approximate client-LLM token usage of each redesign session.

\begin{table}[H]
\centering
\small
\caption{Approximate token usage per redesign session (client LLM: Claude Opus 5.5, medium effort). Input is the total minus output.}
\label{tab:si_tokens}
\begin{tabular}{lrrr}
\toprule
Session & Input & Output & Total \\
\midrule
PH 13-8 Mo & 1.56\,M & 0.23\,M & 1.79\,M \\
Eglin & 5.4\,M & 0.14\,M & 5.5\,M \\
AerMet 100 & 2.7\,M & 0.06\,M & 2.78\,M \\
USAF-96 & 2.0\,M & 0.18\,M & 2.14\,M \\
\midrule
All four & 11.6\,M & 0.61\,M & 12.2\,M \\
\bottomrule
\end{tabular}
\end{table}

\section{Experimental Results}
\label{si:exp}

Each design was cast as a button of approximately 30\,g by induction melting (Indutherm MC20V) from the charged compositions in Table~\ref{tab:si_cast}. The buttons were then heat-treated in a furnace following the selected heat-treatment route listed in
Table~\ref{tab:si_agent_cases}. Rockwell C hardness was measured on a ground flat face of each heat-treated button following ASTM E18, with the number of indents per button given in Table~\ref{tab:si_hardness}, and converted to an estimated UTS using ASTM A370. 

\begin{table}[H]
\centering
\footnotesize
\setlength{\tabcolsep}{2pt}
\renewcommand{\arraystretch}{0.95}
\caption{Anchors and cast designs: predicted properties (mean, CV+ lower
bound $L$ in parentheses), published anchor properties (\emph{Reported}), and
the composition charged into each 30\,g button (\emph{Charged}). Compositions
in wt\%, Fe balance; cost at USGS 2026 unit prices; $d$ is the support
distance (gate 1.5).}
\label{tab:si_cast}
\begin{tabular}{>{\raggedright\arraybackslash}p{0.1\linewidth}
                l
                >{\raggedright\arraybackslash}p{0.34\linewidth}
                cccc
                c}
\toprule
Anchor & & Composition (wt\%) & YS (MPa) & UTS (MPa) & El (\%) & \$/kg & $d$ \\
\midrule
USAF-96 & Anchor & C~0.28, Mn~0.62, Si~0.96, Cr~2.52, Ni~0.95, Mo~0.91, V~0.064, Cu~0.01, Al~0.013
  & 1376 (1246) & 1665 (1557) & 12.4 (9.7) & 0.90 & 0.00 \\
 & Reported & as anchor (true) & 1342 & 1724 & 14.5 & -- & -- \\
 & Design & C~0.297, Mn~0.939, Si~0.985, Cr~2.838, Ni~0.597, Mo~0.374, Al~0.026; V, Cu~0
  & 1343 (1183) & 1680 (1562) & 12.1 (9.4) & 0.57 & 0.62 \\
 & Charged & C~0.316, Mn~0.939, Si~0.986, Cr~2.858, Ni~0.633, Mo~0.390, Al~0.030
  & 1356 (1199) & 1702 (1581) & 12.1 (9.3) & 0.58 & 0.63 \\
\multicolumn{8}{p{0.96\linewidth}}{\emph{Reason chosen:} LLM's recommended candidate, from the Cr-carbide region (not
  on its session's front): Cr carbides and Mn take over the temper resistance
  and hardenability lost with Mo, V and part of the Ni; C is raised slightly.} \\
\midrule
Eglin & Anchor & C~0.28, Mn~0.74, Si~1.00, Cr~2.75, Ni~1.03, Mo~0.36, W~1.17, V~0.06, Cu~0.10, Al~0.011, Ca~0.02
  & 1385 (1224) & 1711 (1586) & 13.0 (10.1) & 1.21 & 0.00 \\
 & Reported & as anchor (true) & 1337 & 1701 & 18.4 & -- & -- \\
 & Design & C~0.280, Mn~0.740, Si~1.000, Cr~3.017, Mo~0.360, Al~0.011; Ni, W, V, Cu, Ca~0
  & 1395 (1232) & 1733 (1600) & 12.7 (10.0) & 0.48 & 0.67 \\
 & Charged & C~0.297, Mn~0.727, Si~1.007, Cr~3.016, Mo~0.380, Al~0.010
  & 1407 (1242) & 1754 (1621) & 12.6 (10.0) & 0.49 & 0.64 \\
\multicolumn{8}{p{0.96\linewidth}}{\emph{Reason chosen:} one of the LLM's three recommendations (C3), and the only one
  that adds an element to replace W (Cr 2.75$\rightarrow$3.02); highest
  predicted UTS and smallest hardenability loss of the three.} \\
\midrule
PH 13-8 Mo & Anchor & C~0.05, Mn~0.10, Si~0.10, Cr~12.75, Ni~8.00, Mo~2.25, Al~1.125
  & 1240 (1087) & 1529 (1397) & 14.0 (10.9) & 2.97 & 0.74 \\
 & Reported & as anchor (true) & 1449 & 1551 & 12.0 & -- & -- \\
 & Design & C~0.050, Mn~0.100, Si~0.100, Cr~12.750, Ni~8.000, Mo~0.886, Al~1.125
  & 1099 (967) & 1341 (1213) & 14.6 (11.8) & 2.27 & 1.50 \\
 & Charged & C~0.060, Mn~0.100, Si~0.100, Cr~12.750, Ni~7.994, Mo~0.890, Al~1.130
  & 1107 (972) & 1357 (1230) & 14.5 (11.7) & 2.28 & 1.50 \\
\multicolumn{8}{p{0.96\linewidth}}{\emph{Reason chosen:} not on the front. The predictor is least accurate on this anchor
  (YS 1240 vs 1449\,MPa reported), so the plain Mo cut was chosen as the most
  defensible low-Mo option: one change to a known alloy, no Ti(C,N), same heat-treatment steps.} \\
\midrule
AerMet 100 & Anchor & C~0.23, Cr~3.10, Ni~11.10, Co~13.40, Mo~1.20
  & 1571 (1398) & 1844 (1690) & 13.1 (9.9) & 8.71 & 0.34 \\
 & Reported & as anchor (true) & 1724 & 1965 & 14.0 & -- & -- \\
 & Design & C~0.339, Mn~0.884, Si~1.084, Cr~2.195, Ni~2.931, Co~2.164, Mo~1.040
  & 1614 (1458) & 1911 (1779) & 11.3 (8.6) & 2.23 & 0.90 \\
 & Charged & C~0.392, Mn~0.878, Si~1.091, Cr~2.221, Ni~2.940, Co~2.188, Mo~1.037
  & 1655 (1499) & 1954 (1822) & 11.0 (8.3) & 2.25 & 1.07 \\
\multicolumn{8}{p{0.96\linewidth}}{\emph{Reason chosen:} LLM's recommended candidate (front point 9): C and Si
  strengthen the martensite in place of Co. The LLM noted it is no longer a
  Ni--Co secondary-hardening steel; we judged it still worth testing.} \\
\bottomrule
\end{tabular}
\end{table}

\begin{table}[H]
\centering
\small
\caption{Rockwell hardness of the design buttons (heat-treated, flat face; mean $\pm$ s.d.\
over $n$ indents) against the anchor alloys' published hardness (midpoint of the published range, with the range in parentheses). UTS is estimated from HRC by ASTM A370 Table~2 (linear
interpolation); retention is design UTS / anchor UTS.}
\label{tab:si_hardness}
\begin{tabular}{llcccc}
\toprule
Alloy & Button & $n$ & HRC & Est.\ UTS (MPa) & Retention \\
\midrule
USAF-96    & Anchor & -- & 49.7 (48.0--51.3) & 1739 & -- \\
           & Design & 25 & $48.3 \pm 2.8$    & 1657 & 0.95 \\
Eglin      & Anchor & -- & 46.9 (45.4--48.3) & 1571 & -- \\
           & Design & 19 & $42.2 \pm 1.6$    & 1350 & 0.86 \\
PH 13-8 Mo & Anchor & -- & 45.0 (43.0--47.0) & 1480 & -- \\
           & Design & 17 & $34.8 \pm 0.7$    & 1074 & 0.73 \\
AerMet 100 & Anchor & -- & 53.5 (53.0--54.0) & 1980 & -- \\
           & Design & 16 & $49.4 \pm 0.5$    & 1727 & 0.87 \\
\bottomrule
\end{tabular}
\end{table}

\end{document}